%% file: paper_template.tex
\documentclass[conference]{IEEEtran}
\usepackage[T1]{fontenc}
\usepackage{times}

\usepackage[numbers]{natbib}
\usepackage{multicol}
\usepackage{xcolor}
\usepackage{graphicx}
\usepackage{amsmath,amssymb}
\usepackage{algorithm}
\usepackage{algpseudocode}
\usepackage[bookmarks=true]{hyperref}  

\begin{document}
\nocite{*}

\title{Alignment-Keyed Replay: Retrieving by Execution Phase to Specialize Vision-Language-Action Models}

\author{\authorblockN{Mateo Andrés Valcárcel Ríos\authorrefmark{1},
Eleni Dimitra Papadopoulou\authorrefmark{2},
Gabriel Esteban Quiñones Morales\authorrefmark{3},\\
Akira Tatsuya Shigemori\authorrefmark{1},
Mariana Isabel Cifuentes Robledo\authorrefmark{4} and
Jason Scott\authorrefmark{5}}
\authorblockA{\authorrefmark{1}Institute of Computer Vision and Robotics Research, University of Girona, Girona, Spain\\
Email: mateo.valcarcel@udg.edu, akira.shigemori@udg.edu}
\authorblockA{\authorrefmark{2}Department of Mechanical Engineering and Aeronautics, University of Patras, Patras, Greece\\
Email: eleni.papadopoulou@upatras.gr}
\authorblockA{\authorrefmark{3}Robotics, Automatics and Computer Vision Group, University of Jaén, Jaén, Spain\\
Email: gabriel.quinones@ujaen.es}
\authorblockA{\authorrefmark{4}Faculty of Engineering, University of San Carlos of Guatemala, Guatemala City, Guatemala\\
Email: mariana.cifuentes@usac.edu.gt}
\authorblockA{\authorrefmark{5}Independent Researcher\\
Email: jasonscott261281@gmail.com}}



%

\maketitle

\input{abstract}

\IEEEpeerreviewmaketitle

\input{intro}
\input{related}
\input{problem}
\input{method}
\input{experiments}
\input{conclusion}

\section*{Acknowledgments}

\bibliographystyle{unsrtnat}
\bibliography{references}

\end{document}

%% file: abstract.tex
\begin{abstract}
When a robot specializes a pretrained policy by replaying past experience,
the replayed samples should match what the robot is doing, not merely what
it sees.
A recent experience-replay method for vision-language-action (VLA) models
retrieves stored samples by cosine similarity between frozen visual embeddings, so
frames from different stages of a manipulation that look alike, such as
approaching an object and retreating from it, can retrieve each other.
We propose phase-aware replay, which changes only the key that ranks replay
candidates.
To separate the stage of execution from appearance, a causal temporal
encoder maps a short window of past visual embeddings to a temporal key, and
we train this encoder with an existing self-supervised video-alignment
objective on successful trajectories.
Retrieval then ranks stored samples by a weighted sum of visual and
temporal-key similarity, and the policy, adaptation objective, replay
capacity, and inference procedure stay unchanged.
We adapt OpenVLA to 10 held-out LIBERO-Long and LIBERO-Spatial
tasks under appearance and layout shifts and compare phase-aware replay with
seven baselines, including matched cosine retrieval and keys
built from elapsed time or pooled frame history, and two
reference conditions.
In our experiments, 34\% of the five nearest cosine neighbors
come from an incompatible phase.
Phase-aware replay raises the fraction of phase-compatible neighbors by
16 points and raises macro target-domain success with
12~target demonstrations by 6.4 percentage points relative to
matched cosine replay (paired 95\% confidence interval
[2.3, 10.5]), with a 0.9-point drop in prior-domain
success.
The results suggest that retrieving by execution phase
rather than appearance aids low-data specialization when visually similar
frames recur across stages of a task.
\end{abstract}

%% file: intro.tex
\label{sec:intro}

\begin{figure*}[t]
  \centering
  \IfFileExists{figures/fig1.jpeg}{%
    \includegraphics[width=\textwidth]{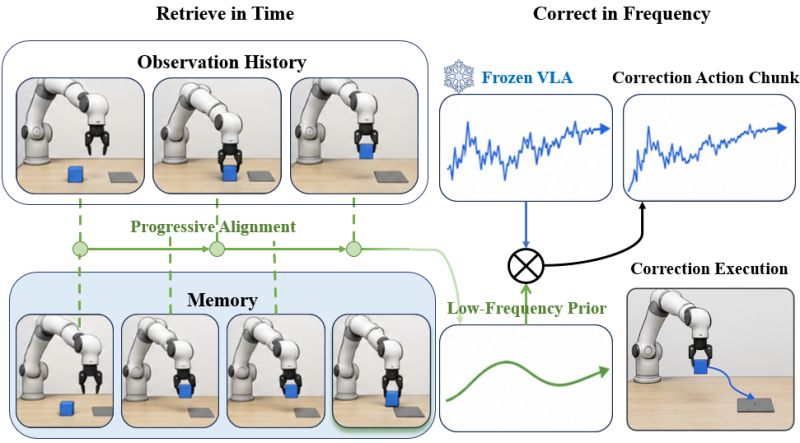}%
  }{%
    \fbox{\parbox[c][5cm][c]{0.95\textwidth}{\centering
      Fig.~1 (figures/fig1.jpeg). (a) same scene,
      different phase. (b) cosine vs.\ phase-aware neighbors.
      (c) adaptation loop with only retrieval changed.}}%
  }
  \caption{Two frames from a LIBERO-Spatial task look alike
  but come from different stages of the task, and their expert actions
  point in opposite directions (a). Cosine retrieval on frozen visual
  embeddings returns neighbors from both stages, whereas phase-aware replay
  returns neighbors from the stage of the query (b). Phase-aware replay
  changes only the retrieval step of adaptation (c).}
  \label{fig:teaser}
\end{figure*}

Vision-language-action (VLA) models map camera images and a language
instruction to robot actions, and after pretraining on large robot datasets
they perform many manipulation tasks~\cite{brohan2023rt2,kim2024openvla,black2024pi0}.
A new setting, such as a kitchen with different lighting or a shelf with a
different layout, still calls for specialization, and each demonstration
collected in that setting costs operator time, so specialization often has
only a few target demonstrations to work with.

Fine-tuning on a few target demonstrations can overfit them and degrade
tasks the policy already performs~\cite{kirkpatrick2017overcoming}.
Experience replay counters this by mixing stored past samples into each
adaptation batch~\cite{rolnick2019experience,chaudhry2019tiny}.
ExpReS-VLA~\cite{syed2025expres} brought retrieval-based replay to VLA
specialization.
It stores frozen visual embeddings of past trajectories in separate success
and failure buffers, retrieves the stored samples with the highest cosine
similarity to each target sample, and adapts the policy with low-rank
adaptation (LoRA)~\cite{hu2022lora} and a contrastive loss between successful
and failed samples.
In its ablations, retrieval contributes the largest gain, which makes the
retrieval rule a natural place to look for further improvement.

Cosine similarity between single-frame embeddings measures appearance, and
appearance does not always determine what the robot should do next.
Before a grasp and after a release, a pick-and-place scene can show the
gripper hovering over the same object, while the expert actions point in
opposite directions (Fig.~\ref{fig:teaser}a).
When retrieval pairs such frames, the replayed action targets conflict with
the target sample, and we hypothesize that this conflict interferes with
adaptation.
Visual nearest neighbors of VLA observations often come from a different
short-horizon intent~\cite{lian2026intentvla}.
We refer to this mismatch as \emph{phase aliasing}, where a phase is a
functional stage of an execution such as approach, grasp, transport, or
release.
Simple temporal cues do not remove phase aliasing.
Elapsed time drifts when executions run at different speeds, a single
progress variable cannot represent a stage that the robot repeats, and a
stack of recent frames adds history without any signal that ties the same
stage together across executions.

We propose \emph{phase-aware replay}, which changes only the key that ranks
replay candidates.
To retrieve by phase rather than appearance, a causal temporal encoder maps
a short window of past frozen visual embeddings to a temporal key.
To make keys from the same stage agree across executions with different
timing, we train the temporal encoder on pairs of successful trajectories
with an existing self-supervised video-alignment objective~\cite{haresh2021lav}
that combines Soft-DTW~\cite{cuturi2017softdtw} with a contrastive
regularizer, and we freeze it before adaptation.
Retrieval then ranks stored samples by a weighted sum of visual and
temporal-key similarity.
The temporal key uses no future frames, actions, outcome labels, or phase
labels, and retrieval runs only during adaptation, so the policy
architecture, adaptation objective, replay capacity, and inference
procedure stay those of ExpReS-VLA.

We evaluate phase-aware replay in simulation by adapting
OpenVLA~\cite{kim2024openvla} to 10 held-out tasks from
LIBERO-Long and LIBERO-Spatial~\cite{liu2023libero} under appearance and
layout shifts.
We compare it with seven baselines, which include matched
cosine retrieval and temporal keys built from elapsed time, pooled frame
history, and a temporal-order encoder, and with two
reference conditions, the unadapted policy and retrieval by annotated phase.
In our experiments, 34\% of the five nearest cosine neighbors
come from an incompatible phase, and phase-aware replay raises the fraction
of phase-compatible neighbors by 16 points.
With 12~target demonstrations, phase-aware replay raises macro target-domain
success by 6.4 percentage points over matched cosine replay
(paired 95\% confidence interval [2.3, 10.5]) with a
0.9-point drop in prior-domain success.
Its success is numerically higher than that of the strongest
simple temporal key, by 3.1 percentage points.
Target and replay gradients point in conflicting directions for
18\% of queries under phase-aware replay and
31\% under cosine replay, which is consistent with reduced
interference.

%% file: related.tex
\section{Related Work}
\label{sec:related}

Phase-aware replay draws on four lines of work, namely the adaptation of
VLA models, experience replay and the selection of replayed samples, the
retrieval of past data for robot learning, and temporal representations of
task phase.
Table~\ref{tab:related} compares phase-aware replay with the prior methods
closest to it.

\begin{table*}[t]
  \centering
  \caption{Methods that retrieve or replay past robot data, compared by the
  key that ranks candidates, the unit they retrieve, and what the retrieved
  data does. DTW denotes dynamic time warping.}
  \label{tab:related}
  \small
  \begin{tabular}{@{}l l l l@{}}
    \hline
    Method & Retrieval key & Retrieved unit & Use of retrieved data \\
    \hline
    Behavior Retrieval~\cite{du2023behavior}
      & learned state-action embedding & transition
      & training data for a policy \\
    STRAP~\cite{memmel2025strap}
      & subsequence DTW on frozen features & sub-trajectory
      & training data for a policy \\
    COLLAGE~\cite{kumar2025collage}
      & weighted features, subsequence DTW & sub-trajectory
      & training data for a policy \\
    ICI-VLA~\cite{yang2026icivla}
      & learned retriever, DTW-mined positives & micro-demonstration
      & in-context input to a fixed VLA \\
    MAP-VLA~\cite{li2025mapvla}
      & trajectory similarity & stage-specific prompt
      & prompt for a frozen VLA \\
    FERT~\cite{yu2026fleet}
      & subsequence DTW on frozen VLA features & trajectory segment
      & fine-tuning a VLA on failures \\
    PHASER~\cite{chen2026phaser}
      & discrete phases from change points & phase-level budget
      & replay in VLA continual learning \\
    ExpReS-VLA~\cite{syed2025expres}
      & cosine on frozen single-frame features & window per target sample
      & replay in VLA specialization \\
    Phase-aware replay
      & cosine plus learned alignment key & window per target sample
      & replay in VLA specialization \\
    \hline
  \end{tabular}
\end{table*}

\subsection{Vision-Language-Action Models and Their Specialization}
\label{sec:related:vla}

Generalist robot policies trained on large multi-robot
datasets~\cite{brohan2022rt1,ghosh2024octo} preceded VLA models, which
fine-tune a pretrained vision-language model to output robot
actions~\cite{brohan2023rt2,li2024roboflamingo,kim2024openvla,black2024pi0,black2025pi05}.
OpenVLA~\cite{kim2024openvla} released open weights and showed that LoRA
adapts the policy to new setups on consumer hardware, and
OpenVLA-OFT~\cite{kim2025oft} raised success on LIBERO by redesigning
action decoding and the fine-tuning loss.
TAIL~\cite{liu2024tail} compared adapter families for continual imitation
with large pretrained models and found LoRA the most effective of those it
tested.
These methods change the architecture, decoding, loss, or adapter of the
policy, whereas phase-aware replay keeps all of them fixed and changes only
which stored samples enter each adaptation batch.

A second line adapts VLAs with reinforcement learning, which learns from
failed rollouts through outcome
rewards~\cite{tan2025ript,lu2025vlarl,li2026simplevlarl,chen2025conrft,liu2026ttvla}.
These methods collect on-policy rollouts during adaptation.
Phase-aware replay, like ExpReS-VLA~\cite{syed2025expres}, adapts from a
fixed set of target demonstrations and stored trajectories and collects no
rollouts during adaptation.

LIBERO~\cite{liu2023libero} benchmarks lifelong robot learning and includes
experience replay among its baselines.
LOTUS~\cite{wan2024lotus} grows a library of skills discovered in
unsegmented demonstrations, and M2Distill~\cite{roy2025m2distill} distills
features across modalities between learning steps without storing data.
For pretrained VLAs, \citet{liu2026forgetmenot} report that experience
replay with small buffers leaves little forgetting, and \citet{zhu2026realcl}
find on real-robot task sequences that the configuration of replay,
including its frequency, affects how much a VLA retains.
These results indicate that replay suits VLAs and leave open which samples
to replay when target data are scarce, the question that phase-aware replay
addresses.

\subsection{Experience Replay and Replay Selection}
\label{sec:related:replay}

Experience replay rehearses stored samples alongside new data to limit
catastrophic forgetting~\cite{kirkpatrick2017overcoming,rolnick2019experience}.
\citet{chaudhry2019tiny} showed that even a very small episodic memory
reduces forgetting, and dark experience replay~\cite{buzzega2020dark} adds
stored network outputs to the replayed labels.
Large language models also forget during continual
fine-tuning~\cite{luo2023empirical}, and rehearsing a small fraction of
earlier data limits that forgetting~\cite{scialom2022fine,ibrahim2024simple}.
These methods draw replay uniformly or by reservoir sampling and do not
match replayed samples to the current training sample.

Other methods choose which samples to store or replay.
Prioritized experience replay~\cite{schaul2016prioritized} samples
transitions by temporal-difference error, and selective experience
replay~\cite{isele2018selective} compares retention rules for lifelong
reinforcement learning.
Gradient-based sample selection~\cite{aljundi2019gradient}, online coreset
selection~\cite{yoon2022online}, and gradient coreset
replay~\cite{tiwari2022gcr} fill the memory by gradient diversity or
gradient matching, and adversarial Shapley value
replay~\cite{shim2021online} scores memory samples with Shapley values
computed from nearest neighbors in a latent space.
Maximally interfered retrieval (MIR)~\cite{aljundi2019online} retrieves the
samples whose loss would rise most after a virtual update.
These rules rank samples by gradients, losses, or single-sample embeddings.
Phase-aware replay ranks stored samples for each target sample by the
stage of execution and needs no gradient computation to do so.
MIR seeks the samples that the current update would harm most, whereas
phase-aware replay seeks samples whose action targets agree with the target
sample.

Gradient episodic memory~\cite{lopezpaz2017gradient} and its averaged
variant~\cite{chaudhry2019efficient} project each update so that it does not
increase the loss on memory samples, gradient projection
memory~\cite{saha2021gradient} restricts updates to subspaces orthogonal to
past tasks, meta-experience replay~\cite{riemer2019learning} meta-learns to
align per-example gradients, and PCGrad~\cite{yu2020gradient} removes
conflicting components between task gradients.
These methods treat a negative inner product between gradients as
interference and alter the update after the batch is formed.
Phase-aware replay alters the batch itself, and in our experiments the
cosine between target and replay gradients serves only as a diagnostic of
interference.

ExpReS-VLA~\cite{syed2025expres} brought retrieval-based replay to VLA
specialization, and phase-aware replay replaces only its retrieval key.
PHASER~\cite{chen2026phaser} is the prior method closest in name and
setting.
It segments demonstrations into discrete phases by change-point detection
on actions with a vision-language model check, allocates replay capacity
across phases, and applies this allocation in task-sequential continual
learning of OpenVLA-OFT on LIBERO.
Phase-aware replay instead learns a continuous temporal key by
self-supervised alignment, retrieves neighbors for each target sample
rather than allocating a budget per phase, and targets low-data
specialization to a shifted domain rather than a sequence of tasks.
FERT~\cite{yu2026fleet} retrieves successful trajectory segments for
fine-tuning a VLA by subsequence dynamic time warping (DTW) over windows of
frozen vision features and joint states, with failed executions as queries.
It shows that temporal windows over frozen VLA features can locate useful
training data.
Phase-aware replay learns the alignment once, so that ranking a candidate
takes two inner products rather than a DTW computation, and it uses
retrieval for replay during specialization rather than for failure
correction.
We know of no prior method that trains an alignment-based temporal key to
retrieve replay samples for each target sample during VLA specialization.

\subsection{Retrieval of Past Data for Robot Learning}
\label{sec:related:retrieval}

Robot learning uses retrieval in two roles, as part of the policy at
execution time and as a way to select training data.
Phase-aware replay belongs to the second role.

Episodic control~\cite{blundell2016model,pritzel2017neural} estimates action
values from nearest neighbors in a memory of past states, and
VINN~\cite{pari2022vinn} acts by locally weighted regression over neighbors
in a self-supervised visual embedding.
RAEA~\cite{zhu2024raea}, REGENT~\cite{sridhar2025regent}, and
Dejavu~\cite{wu2025dejavu} condition policies on retrieved experience, and
RICL~\cite{sridhar2025ricl} post-trains a VLA to use retrieved
demonstrations in context.
Several recent retrievers account for the stage of a task.
MAP-VLA~\cite{li2025mapvla} retrieves stage-specific soft prompts for a
frozen VLA, ICI-VLA~\cite{yang2026icivla} trains a retriever with
DTW-mined positives to supply demonstrations aligned in phase and geometry,
and Robota-Embed~\cite{liu2026robotaembed} learns a VLA embedding that
encodes task, execution stage, and continuation.
These retrievers share the premise of phase-aware replay that appearance
alone does not identify the stage of a task, but they condition the policy
at execution time, whereas phase-aware replay retrieves only to form
adaptation batches and leaves execution unchanged.
Other methods retrieve from the robot's own history within an
episode~\cite{sridhar2026memer,shah2026halo}, while phase-aware replay
retrieves across stored executions.
\citet{liu2026whenretrieval} find that, within RICL, no retrieval rule
consistently outperforms the others and random retrieval performs
competitively, which motivates the random-replay baseline in
Sec.~\ref{sec:experiments}.

Behavior Retrieval~\cite{du2023behavior} retrieves transitions near the
target demonstrations in a learned state-action embedding,
SAILOR~\cite{nasiriany2022sailor} retrieves sub-trajectories in a skill
space trained with a temporal-predictability objective,
FlowRetrieval~\cite{lin2024flowretrieval} matches motion through an
optical-flow embedding, and importance-weighted
retrieval~\cite{xie2025iwr} replaces nearest-neighbor selection with
density-ratio weights.
STRAP~\cite{memmel2025strap} and COLLAGE~\cite{kumar2025collage} retrieve
sub-trajectories by subsequence DTW over frozen foundation-model features,
and PHASE~\cite{siburian2026phase} retrieves insertion data by contact
phases segmented from tactile signals.
These methods select training data offline for a policy trained on the
retrieved and target data, and STRAP, COLLAGE, and PHASE align sequences
at query time.
Phase-aware replay retrieves during the adaptation of a pretrained VLA,
once for each target sample, and moves alignment into a trained encoder so
that ranking uses inner products.
RARA~\cite{kang2026rara} retrieves pretraining demonstrations during
few-shot fine-tuning and uses them to anchor representations against drift,
a role closer to regularization than to replay.

Data curation methods select at a coarser level.
ReMix~\cite{hejna2024remix} weights whole datasets in a pretraining
mixture, DataMIL~\cite{dass2026datamil} estimates the effect of clusters of
sub-trajectories on policy loss with datamodels, and
CUPID~\cite{agia2025cupid} ranks demonstrations by their influence on
closed-loop return.
These methods curate datasets or demonstrations before training, while
phase-aware replay ranks individual stored windows for each target sample.

\subsection{Temporal Alignment, Phase, and Progress}
\label{sec:related:temporal}

Self-supervised alignment learns frame embeddings that correspond across
executions of the same activity.
Time-contrastive networks~\cite{sermanet2018tcn} pull together simultaneous
views and push apart temporally distant frames, and temporal
cycle-consistency (TCC)~\cite{dwibedi2019tcc} matches frames across videos
through cycle-consistent nearest neighbors.
Soft-DTW~\cite{cuturi2017softdtw} makes DTW differentiable, and
D3TW~\cite{chang2019d3tw} and GTA~\cite{hadji2021representation} build
alignment objectives on such relaxations.
VAVA~\cite{liu2022learning} aligns with optimal transport under priors for
background frames and nonmonotonic order, and CARL~\cite{chen2022frame}
learns frame-wise representations of long videos with sequence-level
contrastive learning.
LAV~\cite{haresh2021lav} combines Soft-DTW alignment with a contrastive
regularizer that keeps embeddings from collapsing, and its representations
support phase classification and progress estimation.
Phase-aware replay reuses the LAV objective to train its temporal encoder
and applies the resulting key to rank replay candidates during policy
adaptation, with TCC and GTA as alternative objectives.

Robotics has used temporally structured embeddings to measure progress.
XIRL~\cite{zakka2021xirl} turns TCC embeddings into a task-progress reward
across embodiments, VIP~\cite{ma2023vip} and LIV~\cite{ma2023liv} learn
representations whose distances track progress toward a goal,
R3M~\cite{nair2022r3m} pretrains visual features with time-contrastive and
video-language objectives, and GVL~\cite{ma2025vision} prompts a
vision-language model to predict the progress of each frame.
These representations serve as rewards, policy inputs, or data filters.
A scalar progress estimate assumes that a task advances monotonically,
whereas an alignment key places each window relative to other executions
without that assumption, and the experiments compare phase-aware replay
with an elapsed-time key.

Movement primitives index motion by a phase variable decoupled from clock
time~\cite{ijspeert2013dynamical,paraschos2013probabilistic}.
CompILE~\cite{kipf2019compile} and LOTUS~\cite{wan2024lotus} segment
demonstrations into discrete sub-skills, and keyframe-focused
imitation~\cite{wen2021keyframe} upweights frames where expert actions
change.
These methods use phase to structure or weight the training of the policy.
Phase-aware replay uses phase only to choose replay samples and represents
it implicitly through alignment rather than through discrete segments.

Perceptual aliasing, in which distinct states produce the same
observation, destabilizes reinforcement learning~\cite{whitehead1991learning}.
Conditioning a behavior-cloning policy on observation history can
disambiguate such states but can also cause copycat behavior and causal
confusion~\cite{wen2020fighting,dehaan2019causal}.
IntentVLA~\cite{lian2026intentvla} reports that many visual nearest
neighbors of VLA observations come from a different short-horizon intent
and adds a history-based intent encoder to the policy.
Phase-aware replay places history in the retrieval key rather than in the
policy, so the inputs of the policy remain those of the pretrained model.

%% file: problem.tex
\section{Problem Statement}
\label{sec:problem}

A robot holds a pretrained policy, a few demonstrations from a new target
domain, and a memory of its own past executions from a prior domain.
The objective is to adapt the policy so that it succeeds in the target
domain without losing success in the prior domain.

\textbf{Policy.}
A pretrained policy $\pi_\theta$ with parameters $\theta$ maps a camera
observation $o_t$, a language instruction $g$, and a proprioceptive state
$q_t$ at time step $t$ to an action,
\begin{equation}
  a_t = \pi_\theta(o_t, g, q_t),
  \label{eq:policy}
\end{equation}
where $q_t$ is empty for a policy that takes no proprioceptive input.

\textbf{Tasks and domains.}
The tasks come from a finite set $\mathcal{K}$ of task templates.
A template $k \in \mathcal{K}$ fixes an instruction $g_k$ and a success
condition.
The robot executes each template in a prior domain and in a target domain,
which differ in appearance or object layout but share the meaning of
$g_k$.

\textbf{Trajectories.}
A trajectory
\begin{equation}
  \tau_i = \bigl(k_i,\, \{(o^i_t, q^i_t, a^i_t)\}_{t=1}^{T_i},\, y_i\bigr)
  \label{eq:trajectory}
\end{equation}
records an execution of template $k_i \in \mathcal{K}$ over $T_i$ time
steps, with outcome $y_i \in \{0, 1\}$, where $y_i = 1$ marks success.
In a successful expert trajectory, $a^i_t$ is the expert action.
In a failed execution by the policy, $a^i_t$ is the action that the policy
executed, and no expert action exists for that step.

\textbf{Data.}
The replay memory $\mathcal{B} = \{\tau_i\}_{i=1}^{N_B}$ holds $N_B$
prior-domain trajectories with either outcome, and $N_B$ stays fixed
during adaptation.
The target set $\mathcal{D} = \{\tau_j\}_{j=1}^{N_D}$ holds $N_D$
successful expert trajectories from the target domain, so $y_j = 1$ for
every $j$.
The index $i$ ranges over $\mathcal{B}$ and the index $j$ over
$\mathcal{D}$, and no execution appears in both sets.

\textbf{Phase.}
Each time step of a trajectory belongs to a phase, a functional stage of
the task such as approach, grasp, transport, or release.
We write $c^i_t \in \mathcal{C}_{k_i}$ for the phase of step $t$ of
$\tau_i$, where $\mathcal{C}_k$ is the finite set of phases of template $k$.
The duration of a phase varies across executions, and a phase can recur
within one execution, so $c^i_t$ is a function of neither $t$ nor the
normalized time $t / T_i$.
In the experiments we derive $c^i_t$ from simulator predicates only to
evaluate retrieval (Sec.~\ref{sec:experiments}).

\textbf{Adaptation.}
An adaptation procedure receives $\pi_\theta$, $\mathcal{D}$, and
$\mathcal{B}$ and returns adapted parameters $\theta'$.
It updates only a fixed set of LoRA parameters on fixed modules with a
fixed rank, and it performs a fixed number $U$ of gradient updates with a
fixed batch size.
It reads $\mathcal{B}$ and $\mathcal{D}$ only during adaptation.
At deployment the robot executes $\pi_{\theta'}$ on the inputs of
\eqref{eq:policy}, without access to $\mathcal{B}$.

\textbf{Objective.}
For a set of evaluation templates $\mathcal{K}_{\mathrm{eval}} \subseteq
\mathcal{K}$, let
\begin{equation}
  S_{\mathrm{tgt}}(\theta') = \frac{1}{|\mathcal{K}_{\mathrm{eval}}|}
  \sum_{k \in \mathcal{K}_{\mathrm{eval}}}
  \Pr\bigl[\, y = 1 \mid \pi_{\theta'},\, k,\, \text{target} \,\bigr]
  \label{eq:success}
\end{equation}
be the success rate of $\pi_{\theta'}$ in the target domain, averaged over
templates, where the probability is over initial states of the
environment, and define $S_{\mathrm{pri}}(\theta')$ in the same way for
the prior domain.
The objective is
\begin{equation}
  \max_{\theta'} \; S_{\mathrm{tgt}}(\theta')
  \quad \text{subject to} \quad
  S_{\mathrm{pri}}(\theta) - S_{\mathrm{pri}}(\theta') \le \epsilon,
  \label{eq:objective}
\end{equation}
where $\epsilon \ge 0$ is the tolerated loss of prior-domain success.
A secondary objective is to reach a given $S_{\mathrm{tgt}}$ with a
smaller $N_D$ or $U$.

\textbf{Assumptions.}
\begin{enumerate}
  \renewcommand{\labelenumi}{(A\arabic{enumi})}
  \item For every $k \in \mathcal{K}_{\mathrm{eval}}$, $\mathcal{B}$
        contains prior-domain trajectories of template $k$, and the
        adaptation procedure receives the template $k_i$ of every
        trajectory.
        A target template with no such trajectories lies outside this
        problem.
        \label{as:compatible}
  \item Expert actions exist only for successful expert trajectories.
        \label{as:labels}
  \item The adaptation procedure and the policy never receive the
        phases $c^i_t$ or simulator states, and at deployment the policy
        receives no future observations.
        \label{as:nolabels}
\end{enumerate}

%% file: method.tex
\section{Method}
\label{sec:method}

\begin{figure*}[t]
  \centering
  \IfFileExists{figures/fig2.jpg}{%
    \includegraphics[width=\textwidth]{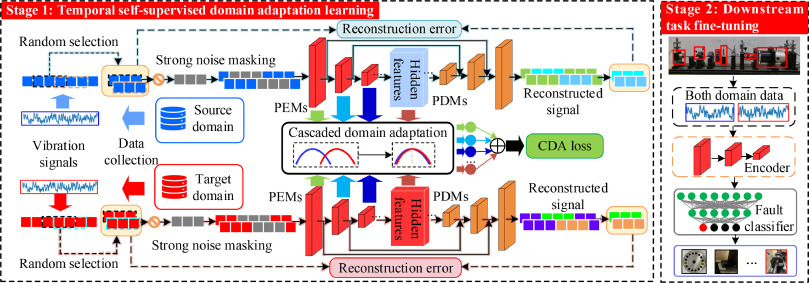}%
  }{%
    \fbox{\parbox[c][4.5cm][c]{0.95\textwidth}{\centering
      Fig.~2 (figures/fig2.jpg). (1) offline key
      learning by alignment. (2) retrieval and LoRA adaptation.
      (3) deployment with the adapted policy only.}}%
  }
  \caption{Phase-aware replay. Before adaptation, a temporal encoder
  $f_\psi$ learns temporal keys $z$ by aligning successful executions of
  the same template (1). During adaptation, each target sample retrieves
  windows from the success and failure buffers by a weighted sum of
  visual and temporal-key similarity, and the policy trains on the target
  sample and the retrieved windows (2). At deployment, the adapted policy
  runs on its native inputs without the memory or the encoder (3).}
  \label{fig:method}
\end{figure*}

Phase-aware replay changes only how adaptation chooses replay samples from
$\mathcal{B}$, so that the samples replayed next to a target sample come
from the same stage of the task as well as from a similar-looking scene.
Before adaptation, it trains a small temporal encoder on successful prior
executions so that windows from the same phase of different executions
receive nearby temporal keys.
During adaptation, it retrieves for each target sample the stored windows
that agree with it in both appearance and temporal key, and the policy
trains on the target sample and the retrieved samples with the loss of
ExpReS-VLA~\cite{syed2025expres}.
At deployment, the robot executes the adapted policy alone.
Fig.~\ref{fig:method} shows the three stages, and
Algorithm~\ref{alg:method} lists them.

\subsection{Visual Embeddings and Causal Windows}
\label{sec:method:windows}

To rank candidates by appearance at low cost, phase-aware replay reuses
the frozen visual features of the policy, as ExpReS-VLA does.
Let $\phi$ denote the frozen, pooled visual encoder of $\pi_\theta$.
For step $t$ of trajectory $\tau_i$, the visual embedding is
\begin{equation}
  e^i_t = \frac{\phi(o^i_t)}{\lVert \phi(o^i_t) \rVert_2}
  \in \mathbb{R}^{d_e},
  \label{eq:embedding}
\end{equation}
with $d_e = 1024$.

A single embedding cannot separate two steps that look alike, so the
temporal encoder reads a short history.
To keep the key computable from what the robot has seen so far, the
history is causal.
The window
\begin{equation}
  E^i_t = \bigl(e^i_{t-(W-1)\Delta},\, \ldots,\, e^i_{t-\Delta},\,
  e^i_t\bigr)
  \label{eq:window}
\end{equation}
holds the $W = 8$ most recent embeddings taken every $\Delta$ steps, where
$\Delta = 4$ steps corresponds to 5~Hz.
Near the start of an execution, positions with negative time index hold
zeros, and a binary mask $m^i_t \in \{0, 1\}^W$ marks the valid positions.

\subsection{Temporal Keys Learned by Alignment}
\label{sec:method:keys}

The temporal encoder $f_\psi$ with parameters $\psi$ maps a window to a
temporal key,
\begin{equation}
  z^i_t = \frac{f_\psi(E^i_t, m^i_t)}{\lVert f_\psi(E^i_t, m^i_t)
  \rVert_2} \in \mathbb{R}^{d_z},
  \label{eq:key}
\end{equation}
with $d_z = 64$.
The encoder projects each embedding to 128 dimensions with a linear layer,
applies two causal temporal convolutions with kernel size 3 and dilations
1 and 2, reads out the final window position under $m^i_t$, and projects
the result to $d_z$ dimensions, for about 0.4M parameters.
The key takes no actions, outcomes, or phase labels as input, so it
depends only on the observations up to step $t$ and remains available
under assumption~(A\ref{as:nolabels}).

To make keys from the same phase agree across executions that proceed at
different speeds, phase-aware replay trains $f_\psi$ to align pairs of
executions in time, following LAV~\cite{haresh2021lav}.
Each training pair consists of two successful trajectories of the same
template, because executions of different templates need not pass through
the same phases in the same order.
For a pair, the encoder produces key sequences
$Z = (z_1, \ldots, z_L)$ and $Z' = (z'_1, \ldots, z'_{L'})$ after
resampling each trajectory to at most $L_{\max} = 64$ ordered time
steps, where $u \in \{1, \ldots, L\}$ indexes $Z$ and
$v \in \{1, \ldots, L'\}$ indexes $Z'$.
The cost of matching step $u$ with step $v$ is
$M_{uv} = \lVert z_u - z'_v \rVert_2^2$, and Soft-DTW with smoothing
$\gamma > 0$, written $\mathrm{SoftDTW}_\gamma(Z, Z')$, computes a
differentiable minimum over monotonic alignments of the summed costs
$M_{uv}$~\cite{cuturi2017softdtw}.

Minimizing the alignment cost alone can collapse the encoder, which then
maps every window to the same key.
To prevent this collapse, the loss adds the contrastive inverse difference
moment (C-IDM) regularizer of LAV, $\mathrm{CIDM}(Z)$, which pulls the keys
of temporally neighboring steps of one sequence together and pushes the
keys of temporally distant steps apart, with a margin that grows with
their separation in time.
The training loss is
\begin{equation}
  \mathcal{L}(\psi) =
  \frac{\mathrm{SoftDTW}_\gamma(Z, Z')}{L + L'}
  + \lambda \left[ \frac{\mathrm{CIDM}(Z)}{L^2}
  + \frac{\mathrm{CIDM}(Z')}{L'^2} \right],
  \label{eq:lav}
\end{equation}
where $\lambda > 0$ weights the regularizer and the denominators make the
loss comparable across sequence lengths.
To expose the encoder to variation in speed and appearance, training
resamples each sequence in time and augments the images of both
trajectories in a pair consistently.
Training never reverses a sequence, because a reversed manipulation
reorders physical stages.
After training, phase-aware replay freezes $\psi$, so that the keys of
stored windows stay fixed and every retrieval rule ranks the same stored
data.
In the experiments, $f_\psi$ trains only on development templates, and
Sec.~\ref{sec:experiments} lists the training settings.

\subsection{Phase-Aware Retrieval}
\label{sec:method:retrieval}

To retrieve samples that match both the scene and the stage of the task,
phase-aware replay scores candidates by visual and temporal-key
similarity.
For a target sample at step $t$ of $\tau_j \in \mathcal{D}$, a candidate is
a stored step $s$ of a trajectory $\tau_i \in \mathcal{B}$ with
$k_i = k_j$, which assumption~(A\ref{as:compatible}) makes possible.
The score of the candidate is
\begin{equation}
  S^{j,t}_{i,s} = (1 - \alpha)\, {e^j_t}^{\top} e^i_s
  + \alpha\, {z^j_t}^{\top} z^i_s,
  \label{eq:score}
\end{equation}
where $\alpha \in [0, 1]$ sets the weight of the temporal key.
Both inner products lie in $[-1, 1]$ because all embeddings and keys have
unit norm.
With $\alpha = 0$, the score reduces to the cosine similarity of
ExpReS-VLA, which defines matched cosine replay, and with $\alpha = 1$ it
uses the temporal key alone.

ExpReS-VLA keeps successful and failed executions in separate buffers, and
phase-aware replay keeps that split.
Let $\mathcal{B}^{+} = \{\tau_i \in \mathcal{B} : y_i = 1\}$ and
$\mathcal{B}^{-} = \{\tau_i \in \mathcal{B} : y_i = 0\}$.
Within each buffer, retrieval shortlists the $K = 5$ candidates with the
highest $S^{j,t}_{i,s}$ and draws from the shortlist without replacement
with probability
\begin{equation}
  p^{j,t}_{i,s} \propto
  \exp\!\left( \frac{S^{j,t}_{i,s}}{\tau_r} - \lambda_r\, \mathrm{age}_i
  \right),
  \label{eq:sampling}
\end{equation}
where $\tau_r = 0.2$ is a temperature, $\mathrm{age}_i$ is the age of
$\tau_i$ in the memory as ExpReS-VLA defines it
, and $\lambda_r = 0.1$ penalizes older
trajectories.
The exponential keeps every probability positive even when a cosine score
is negative.
Retrieval draws $n^{+} = 3$ windows from $\mathcal{B}^{+}$ and
$n^{-} = 2$ from $\mathcal{B}^{-}$.
To keep one execution from dominating a retrieval set, retrieval takes at
most one window per trajectory, and when a buffer holds fewer eligible
trajectories it takes all of them and the loss averages over the windows
actually retrieved.
Phase-aware replay selects $\alpha$ from $\{0, 0.25, 0.5, 0.75, 1\}$ on
validation templates before any test evaluation, and the experiments use
$\alpha = 0.5$.
Every matched baseline in Sec.~\ref{sec:experiments} shares the template
filter, shortlist, sampling rule, and counts, and differs only in the
score.

\subsection{Adaptation Objective}
\label{sec:method:objective}

To attribute any change in adaptation to retrieval alone, phase-aware
replay keeps the training objective of ExpReS-VLA.
Each batch holds target samples and the windows retrieved for them.
The policy minimizes
\begin{equation}
  \mathcal{L}_{\mathrm{adapt}} =
  \ell_{\mathrm{BC}}(\mathcal{D}_b)
  + \ell_{\mathrm{BC}}(\mathcal{R}^{+}_b)
  + \beta\, \mathcal{L}_{\mathrm{THCL}}(\mathcal{R}^{+}_b,
  \mathcal{R}^{-}_b),
  \label{eq:adapt}
\end{equation}
where $\mathcal{D}_b$ is the set of target samples in batch $b$,
$\mathcal{R}^{+}_b$ and $\mathcal{R}^{-}_b$ are the windows retrieved for
them from $\mathcal{B}^{+}$ and $\mathcal{B}^{-}$, $\ell_{\mathrm{BC}}$ is
the native behavior cloning (BC) loss of the policy (token cross-entropy
for OpenVLA), $\mathcal{L}_{\mathrm{THCL}}$ is the thresholded hybrid
contrastive loss (THCL) of ExpReS-VLA, and $\beta$ is its weight in
ExpReS-VLA.
Actions from failed executions never enter $\ell_{\mathrm{BC}}$, which
follows from assumption~(A\ref{as:labels}).
Only the LoRA parameters change, for $U$ updates.

\subsection{Replay Payload and Memory Cost}
\label{sec:method:payload}

The keys $e^i_s$ and $z^i_s$ only index the memory, and the policy needs
its own inputs to compute $\ell_{\mathrm{BC}}$, because a pooled embedding
does not replace the visual tokens that $\pi_\theta$ consumes.
Each stored window therefore keeps the keys for indexing and a separate
payload in the input format of the policy, either cached encoder outputs or
compressed images, and every retrieval rule in the experiments uses the same payload.
The temporal key adds $2 d_z = 128$ bytes per window in 16-bit floating
point, and $f_\psi$ adds its parameters once.
At deployment, phase-aware replay adds no computation, because the robot
discards $\mathcal{B}$ and $f_\psi$ and executes $\pi_{\theta'}$.

\begin{algorithm}[t]
  \caption{Phase-aware replay}
  \label{alg:method}
  \begin{algorithmic}[1]
    \Statex \textbf{Before adaptation}
    \State Compute $e^i_t$ for every step of every $\tau_i \in \mathcal{B}$
           and $\tau_j \in \mathcal{D}$ with the frozen $\phi$
    \State Train $f_\psi$ on pairs of successful same-template trajectories
           by minimizing \eqref{eq:lav}, then freeze $\psi$
    \State Compute $z^i_t$ for every stored and target step with
           \eqref{eq:key}
    \Statex \textbf{Adaptation}
    \For{$b = 1, \ldots, U$}
      \State Draw target samples $\mathcal{D}_b$ from $\mathcal{D}$
      \For{each target sample $(j, t) \in \mathcal{D}_b$}
        \State Score same-template candidates in $\mathcal{B}^{+}$ and
               $\mathcal{B}^{-}$ with \eqref{eq:score}
        \State Shortlist the top $K$ per buffer and draw $n^{+}$ and
               $n^{-}$ windows with \eqref{eq:sampling}
      \EndFor
      \State Update the LoRA parameters with one gradient step on
             \eqref{eq:adapt}
    \EndFor
    \Statex \textbf{Deployment}
    \State Execute $\pi_{\theta'}$ on $(o_t, g, q_t)$ without
           $\mathcal{B}$ or $f_\psi$
  \end{algorithmic}
\end{algorithm}

%% file: experiments.tex
\section{Experiments}
\label{sec:experiments}

We evaluate phase-aware replay in simulation on 10 test
templates from LIBERO-Long and LIBERO-Spatial~\cite{liu2023libero},
against seven baselines and two reference
conditions, with ablations of the temporal key and the retrieval rule.
This section states the hypotheses, describes the setup, and reports
results for each hypothesis.

\subsection{Hypotheses}
\label{sec:exp:hypotheses}

Each hypothesis names a metric, the result that supports it, and what a
contrary result would indicate.
Sec.~\ref{sec:exp:metrics} defines the metrics.

\textbf{H1 (aliasing of visual keys).}
Under matched cosine replay ($\alpha = 0$ in \eqref{eq:score}), a large
share of the $K$ shortlisted neighbors come from a phase that differs from
the phase of the target sample.
A result supports H1 if at least 20\% of the top-5 neighbors of held-out
annotated target samples are phase-incompatible in both suites.
A smaller share would indicate that visual keys rarely alias phases in
these tasks, so that changing the key has little to improve.

\textbf{H2 (temporal keys retrieve by phase).}
The temporal key $z$ raises the fraction of phase-compatible neighbors.
A result supports H2 if phase-aware replay raises compatible
precision@5 by at least 10 points over matched cosine replay and exceeds
every simple temporal key.
If an elapsed-time or pooled-history key matches it, alignment training
would add nothing beyond a simple temporal cue.

\textbf{H3 (target success).}
Retrieval by $S$ with the learned $\alpha$ raises target success.
A result supports H3 if, at $N_D = 12$ and fixed $U$, phase-aware replay
raises $S_{\mathrm{tgt}}$ by at least 5 percentage points over matched
cosine replay and the paired 95\% confidence interval excludes zero.
A gain in retrieval without a gain in success would indicate that phase
mismatch in replay does not limit adaptation.

\textbf{H4 (preservation).}
Phase-aware replay does not lose prior-domain success relative to matched
cosine replay.
A result supports H4 if the lower 95\% confidence bound of the difference
in $S_{\mathrm{pri}}$ lies above $-3$ points.

\textbf{H5 (efficiency).}
Phase-aware replay reaches the target success of matched cosine replay
with fewer target demonstrations or updates.
A result supports H5 if phase-aware replay at a smaller $N_D$ or $U$
reaches success within the SEM over seeds of matched cosine replay at the
next larger value.

\subsection{Setup}
\label{sec:exp:setup}

\textbf{Policy.}
The policy is OpenVLA~\cite{kim2024openvla}, starting from its released
checkpoints fine-tuned on LIBERO-Long and LIBERO-Spatial.
To test whether the effect transfers to another backbone, we repeat three
methods with OpenVLA-OFT~\cite{kim2025oft}.
The pretrained policy may have seen the test templates during its LIBERO
fine-tuning, so held-out here means held out from training $f_\psi$ and
from all hyperparameter selection, not unseen by the policy.

\textbf{Templates and splits.}
We use 20 templates, 10 from each suite.
Before viewing any result, we assign three templates per suite to
development, two to validation, and five to testing, which gives 10 test
templates.
Development templates train $f_\psi$, validation templates select $\alpha$,
$\gamma$, and $\lambda$, and test templates produce every reported result.

\textbf{Domains.}
For each test template, the prior domain uses the native LIBERO scene.
We create the target domain by changing table and object textures and
lighting, or by moving objects and receptacles to reachable positions that
keep the instruction valid, and we label the two kinds of shift separately.

\textbf{Data sources.}
The prior expert trajectories in $\mathcal{B}$ are 30 of the human
demonstrations that LIBERO provides for each template.
The failed trajectories in $\mathcal{B}$ are up to 30 rollouts of the
pretrained policy in the prior domain that end in failure, and we report
the number obtained per template in Table~\ref{tab:main}.
The target demonstrations in $\mathcal{D}$ come from teleoperating the robot in the target domain, with
$N_D \in \{4, 12, 24\}$ drawn as nested subsets.
Replay, target demonstrations, and evaluation use disjoint initial states
and seeds.

\textbf{Phase annotations.}
To evaluate retrieval, we label the phase $c^i_t$ of every step from
simulator states of the gripper and objects and from task predicates,
with phases such as approach, grasp, transport, release, and retreat, plus
the identity of the current subgoal in multi-object tasks.
We mark transitions and repeated phases separately.
Two annotators, blind to the retrieval method, check a stratified subset
of 200 windows, with Cohen's
$\kappa = 0.81$.
No annotation, simulator state, or outcome reaches $f_\psi$ or the policy.

\textbf{Training settings.}
The temporal encoder trains with AdamW at a learning rate of
$3 \times 10^{-4}$, 16 trajectory pairs per batch, and at most 20 epochs
with early stopping on validation alignment.
We select $\gamma \in \{0.05, 0.1, 0.5\}$ and $\lambda \in \{0.1, 1, 10\}$
by alignment accuracy on validation templates, which gives
$\gamma = 0.1$ and $\lambda = 1$.
Adaptation uses LoRA of rank 32 on all linear layers for $U = 2000$
updates with AdamW at a learning rate of $5 \times 10^{-4}$ and a batch
size of 16, identical for every method.

\subsection{Baselines, Reference Conditions, and Ablations}
\label{sec:exp:baselines}

The seven baselines isolate the value of replay, of
similarity-based retrieval, and of simple temporal cues.
\begin{enumerate}
  \item \emph{Target-only LoRA} adapts on $\mathcal{D}$ without replay.
  \item \emph{Random replay} draws $n^{+}$ and $n^{-}$ windows uniformly
        from same-template trajectories.
  \item \emph{ExpReS-VLA}~\cite{syed2025expres} runs the released
        implementation with its own sampling rule.
  \item \emph{Matched cosine replay} uses \eqref{eq:score} with
        $\alpha = 0$ and is the primary comparison.
  \item \emph{Cosine with elapsed time} replaces ${z^j_t}^{\top} z^i_s$ in
        \eqref{eq:score} with $1 - 2 \lvert t - s \rvert / \hat{T}_k$,
        where $\hat{T}_k$ is the median length of template-$k$ trajectories
        in $\mathcal{B}$, so the key never uses the future length of the
        current execution.
  \item \emph{Cosine with history pooling} replaces $z$ with the mean of the
        $W$ embeddings in $E^i_t$, projected to $d_z$ dimensions by
        a principal component projection fitted on
        development windows.
  \item \emph{Cosine with a temporal-order encoder} trains the architecture
        of $f_\psi$ to classify the temporal order of two windows from one
        execution, without Soft-DTW.
\end{enumerate}
Baselines 4--7 share the template filter, shortlist, sampling rule, and
counts of Sec.~\ref{sec:method:retrieval}.
The two reference conditions bound the comparison.
The \emph{unadapted policy} shows success before adaptation, and
\emph{oracle phase retrieval} restricts candidates to the annotated phase
of the target sample and ranks them by cosine, which no deployable method
can do under assumption~(A\ref{as:nolabels}).

The ablations remove one part of phase-aware replay at a time.
They set $\alpha = 1$, drop the Soft-DTW term of \eqref{eq:lav}, drop the
C-IDM term, train on shuffled cross-execution pairs, vary
$W \in \{1, 4, 8, 16\}$, replace $\mathcal{L}_{\mathrm{adapt}}$ with
BC alone, replay successes only, and compare equal window count with
equal byte budget.
To bound compute, the ablations run on the validation templates and on
four test templates that we fixed before training.

\subsection{Metrics and Statistics}
\label{sec:exp:metrics}

\textbf{Success.}
The primary endpoint is $S_{\mathrm{tgt}}$ at $N_D = 12$ and fixed $U$,
averaged over the 10 test templates with equal weight.
We train 5 adaptation seeds per method and template and evaluate each
adapted policy from 30 initial states shared across methods, which gives
1,500 rollouts per method.
For each method we report the mean and the standard error of the mean
(SEM) over the 5 seeds, where the value of a seed is its average over
templates.
We compute the paired difference between phase-aware replay and matched
cosine replay and its 95\% confidence interval by a hierarchical bootstrap
with 10,000 draws that resamples templates, then seeds within a template,
then initial states.
Secondary contrasts use Holm correction within each family, and a
template-level paired permutation test checks the primary result.
With 10 templates, these intervals describe these templates and do not
license inference to all manipulation tasks.

\textbf{Retrieval.}
A neighbor is phase-compatible with a target sample if both share the
subgoal and the phase, with a transition tolerance of
2 steps fixed on validation.
Compatible precision@5 is the fraction of the top-5 shortlisted neighbors
that are phase-compatible, computed over all target samples of the test
templates, including samples with no compatible candidate.
We also report the mean reciprocal rank of the first compatible neighbor
and the chance level under the template filter.

\textbf{Interference.}
To probe the mechanism behind H3, we compute at a common checkpoint the
cosine between the BC gradient of a target sample and the BC gradient of
its retrieved successful windows over the LoRA parameters, for a fixed
set of 200 target samples per method, and report the fraction of negative
values.
This diagnostic measures local gradient conflict and does not by itself
establish that conflict causes forgetting.

\textbf{Preservation and cost.}
We evaluate $S_{\mathrm{pri}}$ before and after adaptation from paired
initial states, and we report memory bytes, adaptation wall time, and peak
GPU memory.

\subsection{One third of cosine neighbors come from an incompatible phase}
\label{sec:exp:h1}

\begin{table}[t]
  \centering
  \caption{Retrieval quality on the test templates. Compatible
  precision@5 (P@5) and mean reciprocal rank (MRR) of the first
  phase-compatible neighbor, in percent.}
  \label{tab:retrieval}
  \small
  \begin{tabular}{@{}lcc@{}}
    \hline
    Retrieval key & P@5 & MRR \\
    \hline
    Chance under template filter & 24.0 & -- \\
    Matched cosine ($\alpha = 0$) & 66.0 & 74.8 \\
    Cosine with elapsed time & 71.3 & 79.0 \\
    Cosine with history pooling & 73.1 & 80.2 \\
    Cosine with temporal-order encoder & 75.9 & 82.6 \\
    Phase-aware replay & 82.0 & 87.9 \\
    \hline
    Oracle phase retrieval & 97.5 & 98.9 \\
    \hline
  \end{tabular}
\end{table}

Under matched cosine replay, 34.0\% of the top-5 neighbors
are phase-incompatible (Table~\ref{tab:retrieval}), with
37.2\% in LIBERO-Long and 30.8\% in
LIBERO-Spatial.
Both suites exceed the 20\% criterion, which supports H1.
Incompatible neighbors concentrate in approach and retreat
windows over the same object, as in Fig.~\ref{fig:teaser}a.

\subsection{Temporal keys raise phase-compatible precision by 16 points}
\label{sec:exp:h2}

Phase-aware replay raises compatible precision@5 from
66.0 to 82.0, a gain of 16
points, and exceeds the strongest simple temporal key, the temporal-order
encoder, by 6.1 points (Table~\ref{tab:retrieval}).
The result meets both criteria, which supports H2.

\subsection{Phase-aware replay raises target success at 12 demonstrations}
\label{sec:exp:h3}

\begin{table}[t]
  \centering
  \caption{Target-domain success $S_{\mathrm{tgt}}$ and prior-domain success
  $S_{\mathrm{pri}}$ at $N_D = 12$, in percent, averaged over 10 test
  templates, mean $\pm$ SEM over 5 seeds. The unadapted policy has no
  adaptation seed. The last row gives the number of
  failed trajectories in $\mathcal{B}$ per template, mean (range).}
  \label{tab:main}
  \small
  \setlength{\tabcolsep}{4pt}
  \begin{tabular}{@{}lcc@{}}
    \hline
    Method & $S_{\mathrm{tgt}}$ & $S_{\mathrm{pri}}$ \\
    \hline
    Unadapted policy & 41.2 & 78.4 \\
    Target-only LoRA & 58.7 $\pm$ 1.9 & 70.1 $\pm$ 1.6 \\
    Random replay & 61.5 $\pm$ 1.7 & 76.9 $\pm$ 1.2 \\
    ExpReS-VLA & 63.0 $\pm$ 1.6 & 77.2 $\pm$ 1.1 \\
    Matched cosine replay & 63.8 $\pm$ 1.5 & 77.5 $\pm$ 1.1 \\
    Cosine with elapsed time & 65.6 $\pm$ 1.6 & 77.3 $\pm$ 1.2 \\
    Cosine with history pooling & 66.4 $\pm$ 1.5 & 77.4 $\pm$ 1.1 \\
    Cosine with temporal order & 67.1 $\pm$ 1.4 & 77.0 $\pm$ 1.2 \\
    Phase-aware replay & 70.2 $\pm$ 1.4 & 76.6 $\pm$ 1.2 \\
    \hline
    Oracle phase retrieval & 72.5 $\pm$ 1.3 & 76.8 $\pm$ 1.1 \\
    \hline
    \multicolumn{3}{@{}l}{Failed trajectories in $\mathcal{B}$:
      22.4 (9--30) per template} \\
    \hline
  \end{tabular}
\end{table}

At $N_D = 12$, phase-aware replay raises $S_{\mathrm{tgt}}$ from
$63.8 \pm 1.5$\% under matched cosine replay to
$70.2 \pm 1.4$\% (mean $\pm$ SEM over seeds), a paired difference of 6.4 percentage
points with a 95\% confidence interval of [2.3, 10.5]
(Table~\ref{tab:main}).
The gain exceeds 5 points and the interval excludes zero, which supports
H3, and the permutation test agrees
($p = 0.004$).
Phase-aware replay reaches numerically higher success than
cosine with a temporal-order encoder, by 3.1 points, but
that difference lies within the Holm-corrected interval
[$-0.9$, 7.0].
Oracle phase retrieval reaches $72.5 \pm 1.3$\%, which suggests that
better phase retrieval leaves 2.3 points of further gain in
these tasks.

The gain differs across templates.
We call a test template high-aliasing if its share of incompatible cosine
neighbors exceeds the median share on the development templates.
In the five high-aliasing templates, phase-aware replay
raises success by $9.8 \pm 2.1$ points, and in the
remaining five by $2.1 \pm 1.8$ points
(mean $\pm$ SEM of the paired difference over seeds).
An untested candidate explanation is that, in low-aliasing
templates, cosine retrieval already returns mostly compatible replay.

On OpenVLA-OFT, phase-aware replay reaches
$88.7 \pm 1.2$\% and matched cosine replay
$85.5 \pm 1.3$\%, a difference of 3.2 points
with a confidence
interval of [$-0.8$, 7.1] that includes zero, so the
replication does not support H3 on that backbone.

\subsection{Prior-domain success changes by less than one point}
\label{sec:exp:h4}

Relative to matched cosine replay, phase-aware replay changes
$S_{\mathrm{pri}}$ by $-0.9$ points with a 95\% confidence
interval of [$-2.6$, 0.8] (Table~\ref{tab:main}).
The lower bound lies above $-3$ points, which supports H4.
Every replay method keeps $S_{\mathrm{pri}}$ within
2 points of the unadapted policy, whereas target-only LoRA
loses 8.3 points, consistent with prior reports that replay
limits forgetting in VLAs~\cite{liu2026forgetmenot}.

\subsection{Twelve demonstrations with phase-aware replay match 24 with cosine replay}
\label{sec:exp:h5}

With $N_D = 12$, phase-aware replay reaches
$70.2 \pm 1.4$\%, within the SEM of matched cosine replay
with $N_D = 24$ ($69.5 \pm 1.3$\%), which supports H5.
With $N_D = 4$, the two reach $57.9 \pm 2.0$\% and
$53.6 \pm 2.2$\%.
Along the update axis, phase-aware replay reaches the final success of
matched cosine replay after 1,200 of the 2000
updates.

\subsection{Phase-compatible replay conflicts less often with target gradients}
\label{sec:exp:mechanism}

Target and replay gradients have a negative cosine for
$31 \pm 2.2$\% of target samples under matched cosine
replay and $18 \pm 1.9$\% under phase-aware replay
(mean $\pm$ SEM over seeds).
Phase-incompatible windows produce negative cosines 2.4
times as often as compatible windows, and templates with more aliasing show
larger success gains (Spearman $\rho = 0.71$ across the
test templates).
These results are consistent with reduced interference as the mechanism
behind H3, and they do not isolate it.

\subsection{Alignment and the window drive the gain}
\label{sec:exp:ablations}

\begin{table}[t]
  \centering
  \caption{Ablations on the validation templates and four test templates.
  $S_{\mathrm{tgt}}$ at $N_D = 12$ in percent, mean $\pm$ SEM over
  5 seeds.}
  \label{tab:ablations}
  \small
  \begin{tabular}{@{}lc@{}}
    \hline
    Variant & $S_{\mathrm{tgt}}$ \\
    \hline
    Phase-aware replay ($W = 8$) & $69.0 \pm 1.7$ \\
    Temporal key only ($\alpha = 1$) & $66.2 \pm 1.9$ \\
    Without Soft-DTW (C-IDM only) & $64.9 \pm 2.0$ \\
    Without C-IDM & $63.5 \pm 2.1$ \\
    Shuffled cross-execution pairs & $64.1 \pm 2.0$ \\
    Window $W = 1$ & $64.3 \pm 2.0$ \\
    Window $W = 4$ & $67.5 \pm 1.8$ \\
    Window $W = 16$ & $68.6 \pm 1.7$ \\
    BC only, matched cosine & $61.0 \pm 2.2$ \\
    BC only, phase-aware & $66.7 \pm 1.9$ \\
    Success buffer only & $67.4 \pm 1.8$ \\
    Equal byte budget & $68.7 \pm 1.7$ \\
    Matched cosine replay & $62.6 \pm 2.0$ \\
    \hline
  \end{tabular}
\end{table}

Removing the Soft-DTW term or training on shuffled pairs lowers success to
within 2.3 points of matched cosine replay
(Table~\ref{tab:ablations}), and removing C-IDM collapses the keys
(mean pairwise key cosine 0.97) and lowers success to
$63.5 \pm 2.1$\%.
A single-frame window ($W = 1$) gives $64.3 \pm 2.0$\%,
and the temporal key alone ($\alpha = 1$) gives
$66.2 \pm 1.9$\%, numerically below the weighted score
($69.0 \pm 1.7$\%).
Without THCL, phase-aware replay still exceeds matched cosine replay by
5.7 points, which indicates that in our experiments the gain
does not require THCL.

\subsection{The temporal key adds 128 bytes per window and under one minute per run}
\label{sec:exp:cost}

\begin{table}[t]
  \centering
  \caption{Memory and compute for matched cosine and phase-aware replay.
  Wall time and peak GPU memory are mean $\pm$ SEM over the 5 seeds of
  all 10 test templates (50 runs per method).}
  \label{tab:cost}
  \small
  \begin{tabular}{@{}lcc@{}}
    \hline
    & Matched cosine & Phase-aware \\
    \hline
    Index bytes per window & 2,048 & 2,176 \\
    Encoder training (GPU-h, once) & -- & 0.6 \\
    Adaptation wall time (min/run) & $9.8 \pm 0.1$ & $10.3 \pm 0.1$ \\
    Peak GPU memory (GB) & $26.1 \pm 0.0$ & $26.3 \pm 0.0$ \\
    Deployment latency & \multicolumn{2}{c}{identical} \\
    \hline
  \end{tabular}
\end{table}

Phase-aware replay adds 128 bytes per window for $z$, a
one-time encoder training cost of 0.6 GPU-hours, and
0.5 minutes per adaptation run (Table~\ref{tab:cost}).
Deployment runs the same adapted policy as every other method, so its
latency does not change.

%% file: conclusion.tex
%
\section{Conclusion}
\label{sec:conclusion}

This paper studied which past experience a robot should replay when it
specializes a pretrained VLA policy from a few demonstrations.
Retrieval by frozen visual embeddings pairs steps that look alike but come
from different stages of a task, and phase-aware replay adds a temporal
key, learned by aligning successful executions, that retrieves by stage of
execution while leaving the policy, the adaptation objective, and
deployment unchanged.
In our experiments on LIBERO-Long and LIBERO-Spatial with
OpenVLA, cosine retrieval returned phase-incompatible neighbors for about
a third of target samples, and phase-aware replay raised both the fraction
of phase-compatible neighbors and target-domain success at 12
demonstrations over matched cosine replay, without a measurable loss of
prior-domain success (H1--H4).
The gain concentrated in templates with frequent aliasing,
exceeded the simple temporal keys only numerically, and did not reach the
supporting criterion on a second backbone.
These results suggest that the retrieval key matters most
when visually similar frames recur across stages of a task, and that a
cheap, learned temporal key is a practical way to account for phase in
replay for VLA specialization.

\section{Limitations and Future Work}
\label{sec:limitations}

The experiments and the method leave several questions open, which we
group by scope, assumptions, and evidence.

\textbf{Scope.}
All experiments run in simulation on 10 test templates from
two LIBERO suites, so the confidence intervals describe these templates
and not manipulation tasks in general.
Real-robot executions vary in speed, contain pauses and regrasps, and
lack simulator predicates, and evaluating phase-aware replay on hardware
is the most direct next step.
The primary backbone is OpenVLA, and on OpenVLA-OFT the
gain did not meet the criterion of H3, which suggests that the benefit
shrinks as the backbone leaves less room for improvement.
Testing on flow-based policies such as $\pi_0$~\cite{black2024pi0}
requires adapting the retrieval to their native training interface.

\textbf{Assumptions.}
Phase-aware replay retrieves only within a task template and requires
prior executions of that template in $\mathcal{B}$, by
assumption~(A\ref{as:compatible}).
A new task with no compatible memory falls back to target-only training,
and retrieval across templates that share phases, such as a grasp common
to several tasks, remains future work.
The temporal encoder aligns executions monotonically, so stages that
repeat or reverse within one execution can receive ambiguous keys, and
alignment objectives that tolerate nonmonotonic order, such as
VAVA~\cite{liu2022learning}, may address this.
The encoder trains on successful executions only, so failed executions
that pass through states absent from successes may receive less reliable
keys.
A single $\alpha$ serves all templates, and a weight that adapts to the
amount of aliasing in a template is a candidate extension.

\textbf{Evidence.}
The phase labels that measure retrieval come from a phase vocabulary and
simulator predicates that we designed, and a different vocabulary could
change the compatibility metrics.
The gradient diagnostic shows that phase-compatible replay conflicts less
often with target gradients, but it does not show that this conflict
causes the loss in target success.
The pretrained checkpoints may have seen the test templates during their
LIBERO fine-tuning, so the results concern specialization to shifted
domains of known tasks rather than learning new tasks.
Prior work reports that experience replay already limits forgetting in
VLAs~\cite{liu2026forgetmenot}, which is consistent with the small
differences in prior-domain success across replay methods, so the main
effect of phase-aware replay lies in target success rather than in
preservation.
Finally, the experiments do not compare phase-aware replay with
phase-level replay allocation~\cite{chen2026phaser}, retrieval of
maximally interfered samples~\cite{aljundi2019online}, or query-time
subsequence DTW over frozen feature windows~\cite{memmel2025strap,yu2026fleet},
and these comparisons would show whether a learned key offers an advantage
over each alternative.

%% file: paper_template.bbl
\begin{thebibliography}{92}
\providecommand{\natexlab}[1]{#1}
\providecommand{\url}[1]{\texttt{#1}}
\expandafter\ifx\csname urlstyle\endcsname\relax
  \providecommand{\doi}[1]{doi: #1}\else
  \providecommand{\doi}{doi: \begingroup \urlstyle{rm}\Url}\fi

\bibitem[McGeer(1990)]{McGeer01041990}
Tad McGeer.
\newblock \href{http://ijr.sagepub.com/content/9/2/62.abstract}{Passive Dynamic
  Walking}.
\newblock \emph{The International Journal of Robotics Research}, 9\penalty0
  (2):\penalty0 62--82, 1990.
\newblock \doi{10.1177/027836499000900206}.
\newblock URL \url{http://ijr.sagepub.com/content/9/2/62.abstract}.

\bibitem[Kalman(1960)]{kalman1960new}
R.E. Kalman.
\newblock A new approach to linear filtering and prediction problems.
\newblock \emph{Journal of Basic Engineering}, 82\penalty0 (1):\penalty0
  35--45, 1960.

\bibitem[Syed et~al.(2026{\natexlab{a}})Syed, Ahuja, Jakobsson, and
  Ichnowski]{syed2025expres}
Shahram~Najam Syed, Yatharth Ahuja, Arthur Jakobsson, and Jeff Ichnowski.
\newblock {ExpReS-VLA}: Specializing vision-language-action models through
  experience replay and retrieval.
\newblock In \emph{IEEE International Conference on Robotics and Automation
  (ICRA)}, 2026{\natexlab{a}}.
\newblock arXiv:2511.06202.

\bibitem[Haresh et~al.(2021)Haresh, Kumar, Coskun, Syed, Konin, Zia, and
  Tran]{haresh2021lav}
Sanjay Haresh, Sateesh Kumar, Huseyin Coskun, Shahram~Najam Syed, Andrey Konin,
  Muhammad~Zeeshan Zia, and Quoc-Huy Tran.
\newblock Learning by aligning videos in time.
\newblock In \emph{IEEE/CVF Conference on Computer Vision and Pattern
  Recognition (CVPR)}, 2021.
\newblock \doi{10.1109/CVPR46437.2021.00550}.

\bibitem[Cuturi and Blondel(2017)]{cuturi2017softdtw}
Marco Cuturi and Mathieu Blondel.
\newblock Soft-{DTW}: A differentiable loss function for time-series.
\newblock In \emph{International Conference on Machine Learning (ICML)}, 2017.

\bibitem[Brohan et~al.(2023{\natexlab{a}})Brohan, Brown, Carbajal, Chebotar,
  Dabis, Finn, Gopalakrishnan, Hausman, Herzog, Hsu, Ibarz, Ichter, Irpan,
  Jackson, Jesmonth, Joshi, Julian, Kalashnikov, Kuang, Leal, Lee, Levine, Lu,
  Malla, Manjunath, Mordatch, Nachum, Parada, Peralta, Perez, Pertsch,
  Quiambao, Rao, Ryoo, Salazar, Sanketi, Sayed, Singh, Sontakke, Stone, Tan,
  Tran, Vanhoucke, Vega, Vuong, Xia, Xiao, Xu, Xu, Yu, and
  Zitkovich]{brohan2022rt1}
Anthony Brohan, Noah Brown, Justice Carbajal, Yevgen Chebotar, Joseph Dabis,
  Chelsea Finn, Keerthana Gopalakrishnan, Karol Hausman, Alex Herzog, Jasmine
  Hsu, Julian Ibarz, Brian Ichter, Alex Irpan, Tomas Jackson, Sally Jesmonth,
  Nikhil~J. Joshi, Ryan Julian, Dmitry Kalashnikov, Yuheng Kuang, Isabel Leal,
  Kuang-Huei Lee, Sergey Levine, Yao Lu, Utsav Malla, Deeksha Manjunath, Igor
  Mordatch, Ofir Nachum, Carolina Parada, Jodilyn Peralta, Emily Perez, Karl
  Pertsch, Jornell Quiambao, Kanishka Rao, Michael Ryoo, Grecia Salazar, Pannag
  Sanketi, Kevin Sayed, Jaspiar Singh, Sumedh Sontakke, Austin Stone, Clayton
  Tan, Huong Tran, Vincent Vanhoucke, Steve Vega, Quan Vuong, Fei Xia, Ted
  Xiao, Peng Xu, Sichun Xu, Tianhe Yu, and Brianna Zitkovich.
\newblock {RT-1}: Robotics transformer for real-world control at scale.
\newblock In \emph{Robotics: Science and Systems (RSS)}, 2023{\natexlab{a}}.

\bibitem[Brohan et~al.(2023{\natexlab{b}})Brohan, Brown, Carbajal, Chebotar,
  Chen, Choromanski, Ding, Driess, Dubey, Finn, Florence, Fu, Gonzalez~Arenas,
  Gopalakrishnan, Han, Hausman, Herzog, Hsu, Ichter, Irpan, Joshi, Julian,
  Kalashnikov, Kuang, Leal, Lee, Lee, Levine, Lu, Michalewski, Mordatch,
  Pertsch, Rao, Reymann, Ryoo, Salazar, Sanketi, Sermanet, Singh, Singh,
  Soricut, Tran, Vanhoucke, Vuong, Wahid, Welker, Wohlhart, Wu, Xia, Xiao, Xu,
  Xu, Yu, and Zitkovich]{brohan2023rt2}
Anthony Brohan, Noah Brown, Justice Carbajal, Yevgen Chebotar, Xi~Chen,
  Krzysztof Choromanski, Tianli Ding, Danny Driess, Avinava Dubey, Chelsea
  Finn, Pete Florence, Chuyuan Fu, Montse Gonzalez~Arenas, Keerthana
  Gopalakrishnan, Kehang Han, Karol Hausman, Alexander Herzog, Jasmine Hsu,
  Brian Ichter, Alex Irpan, Nikhil Joshi, Ryan Julian, Dmitry Kalashnikov,
  Yuheng Kuang, Isabel Leal, Lisa Lee, Tsang-Wei~Edward Lee, Sergey Levine, Yao
  Lu, Henryk Michalewski, Igor Mordatch, Karl Pertsch, Kanishka Rao, Krista
  Reymann, Michael Ryoo, Grecia Salazar, Pannag Sanketi, Pierre Sermanet,
  Jaspiar Singh, Anikait Singh, Radu Soricut, Huong Tran, Vincent Vanhoucke,
  Quan Vuong, Ayzaan Wahid, Stefan Welker, Paul Wohlhart, Jialin Wu, Fei Xia,
  Ted Xiao, Peng Xu, Sichun Xu, Tianhe Yu, and Brianna Zitkovich.
\newblock {RT-2}: Vision-language-action models transfer web knowledge to
  robotic control.
\newblock In \emph{Conference on Robot Learning (CoRL)}, 2023{\natexlab{b}}.

\bibitem[{Octo Model Team} et~al.(2024){Octo Model Team}, Ghosh, Walke,
  Pertsch, Black, Mees, Dasari, Hejna, Kreiman, Xu, Luo, Tan, Chen, Sanketi,
  Vuong, Xiao, Sadigh, Finn, and Levine]{ghosh2024octo}
{Octo Model Team}, Dibya Ghosh, Homer Walke, Karl Pertsch, Kevin Black, Oier
  Mees, Sudeep Dasari, Joey Hejna, Tobias Kreiman, Charles Xu, Jianlan Luo,
  You~Liang Tan, Lawrence~Yunliang Chen, Pannag Sanketi, Quan Vuong, Ted Xiao,
  Dorsa Sadigh, Chelsea Finn, and Sergey Levine.
\newblock Octo: An open-source generalist robot policy.
\newblock In \emph{Robotics: Science and Systems (RSS)}, 2024.

\bibitem[Kim et~al.(2024)Kim, Pertsch, Karamcheti, Xiao, Balakrishna, Nair,
  Rafailov, Foster, Lam, Sanketi, Vuong, Kollar, Burchfiel, Tedrake, Sadigh,
  Levine, Liang, and Finn]{kim2024openvla}
Moo~Jin Kim, Karl Pertsch, Siddharth Karamcheti, Ted Xiao, Ashwin Balakrishna,
  Suraj Nair, Rafael Rafailov, Ethan Foster, Grace Lam, Pannag Sanketi, Quan
  Vuong, Thomas Kollar, Benjamin Burchfiel, Russ Tedrake, Dorsa Sadigh, Sergey
  Levine, Percy Liang, and Chelsea Finn.
\newblock {OpenVLA}: An open-source vision-language-action model.
\newblock In \emph{Conference on Robot Learning (CoRL)}, 2024.

\bibitem[Kim et~al.(2025)Kim, Finn, and Liang]{kim2025oft}
Moo~Jin Kim, Chelsea Finn, and Percy Liang.
\newblock Fine-tuning vision-language-action models: Optimizing speed and
  success.
\newblock In \emph{Robotics: Science and Systems (RSS)}, 2025.

\bibitem[Black et~al.(2025)Black, Brown, Driess, Esmail, Equi, Finn, Fusai,
  Groom, Hausman, Ichter, Jakubczak, Jones, Ke, Levine, Li-Bell, Mothukuri,
  Nair, Pertsch, Shi, Tanner, Vuong, Walling, Wang, and
  Zhilinsky]{black2024pi0}
Kevin Black, Noah Brown, Danny Driess, Adnan Esmail, Michael Equi, Chelsea
  Finn, Niccolo Fusai, Lachy Groom, Karol Hausman, Brian Ichter, Szymon
  Jakubczak, Tim Jones, Liyiming Ke, Sergey Levine, Adrian Li-Bell, Mohith
  Mothukuri, Suraj Nair, Karl Pertsch, Lucy~Xiaoyang Shi, James Tanner, Quan
  Vuong, Anna Walling, Haohuan Wang, and Ury Zhilinsky.
\newblock $\pi_0$: A vision-language-action flow model for general robot
  control.
\newblock In \emph{Robotics: Science and Systems (RSS)}, 2025.

\bibitem[{Physical Intelligence} et~al.(2025){Physical Intelligence}, Black,
  Brown, Darpinian, Dhabalia, Driess, Esmail, Equi, Finn, Fusai, Galliker,
  Ghosh, Groom, Hausman, Ichter, Jakubczak, Jones, Ke, LeBlanc, Levine,
  Li-Bell, Mothukuri, Nair, Pertsch, Ren, Shi, Smith, Springenberg, Stachowicz,
  Tanner, Vuong, Walke, Walling, Wang, Yu, and Zhilinsky]{black2025pi05}
{Physical Intelligence}, Kevin Black, Noah Brown, James Darpinian, Karan
  Dhabalia, Danny Driess, Adnan Esmail, Michael Equi, Chelsea Finn, Niccolo
  Fusai, Manuel~Y. Galliker, Dibya Ghosh, Lachy Groom, Karol Hausman, Brian
  Ichter, Szymon Jakubczak, Tim Jones, Liyiming Ke, Devin LeBlanc, Sergey
  Levine, Adrian Li-Bell, Mohith Mothukuri, Suraj Nair, Karl Pertsch, Allen~Z.
  Ren, Lucy~Xiaoyang Shi, Laura Smith, Jost~Tobias Springenberg, Kyle
  Stachowicz, James Tanner, Quan Vuong, Homer Walke, Anna Walling, Haohuan
  Wang, Lili Yu, and Ury Zhilinsky.
\newblock $\pi_{0.5}$: A vision-language-action model with open-world
  generalization.
\newblock In \emph{Conference on Robot Learning (CoRL)}, 2025.

\bibitem[Li et~al.(2024)Li, Liu, Zhang, Yu, Xu, Wu, Cheang, Jing, Zhang, Liu,
  Li, and Kong]{li2024roboflamingo}
Xinghang Li, Minghuan Liu, Hanbo Zhang, Cunjun Yu, Jie Xu, Hongtao Wu, Chilam
  Cheang, Ya~Jing, Weinan Zhang, Huaping Liu, Hang Li, and Tao Kong.
\newblock Vision-language foundation models as effective robot imitators.
\newblock In \emph{International Conference on Learning Representations
  (ICLR)}, 2024.

\bibitem[Hu et~al.(2022)Hu, Shen, Wallis, Allen-Zhu, Li, Wang, Wang, and
  Chen]{hu2022lora}
Edward~J. Hu, Yelong Shen, Phillip Wallis, Zeyuan Allen-Zhu, Yuanzhi Li, Shean
  Wang, Lu~Wang, and Weizhu Chen.
\newblock {LoRA}: Low-rank adaptation of large language models.
\newblock In \emph{International Conference on Learning Representations
  (ICLR)}, 2022.

\bibitem[Liu et~al.(2024)Liu, Zhang, Asadi, Liu, Zhao, Sabach, and
  Fakoor]{liu2024tail}
Zuxin Liu, Jesse Zhang, Kavosh Asadi, Yao Liu, Ding Zhao, Shoham Sabach, and
  Rasool Fakoor.
\newblock {TAIL}: Task-specific adapters for imitation learning with large
  pretrained models.
\newblock In \emph{International Conference on Learning Representations
  (ICLR)}, 2024.

\bibitem[Tan et~al.(2025)Tan, Dou, Zhao, and Kr{\"a}henb{\"u}hl]{tan2025ript}
Shuhan Tan, Kairan Dou, Yue Zhao, and Philipp Kr{\"a}henb{\"u}hl.
\newblock Interactive post-training for vision-language-action models.
\newblock \emph{arXiv preprint arXiv:2505.17016}, 2025.

\bibitem[Chen et~al.(2025)Chen, Tian, Liu, Zhou, Li, and Zhao]{chen2025conrft}
Yuhui Chen, Shuai Tian, Shugao Liu, Yingting Zhou, Haoran Li, and Dongbin Zhao.
\newblock {ConRFT}: A reinforced fine-tuning method for {VLA} models via
  consistency policy.
\newblock In \emph{Robotics: Science and Systems (RSS)}, 2025.

\bibitem[Syed et~al.(2026{\natexlab{b}})Syed, Jakobsson, Hao, and
  Ichnowski]{syed2026ahead}
Shahram~Najam Syed, Arthur Jakobsson, Haoran Hao, and Jeffrey Ichnowski.
\newblock Intercepting the future: Latent-space predictive world model for
  dynamic {VLA} manipulation.
\newblock In \emph{Conference on Robot Learning (CoRL)}, 2026{\natexlab{b}}.
\newblock arXiv:2606.02486.

\bibitem[Lu et~al.(2025)Lu, Guo, Zhang, Zhou, Jiang, Gao, Tang, and
  Wang]{lu2025vlarl}
Guanxing Lu, Wenkai Guo, Chubin Zhang, Yuheng Zhou, Haonan Jiang, Zifeng Gao,
  Yansong Tang, and Ziwei Wang.
\newblock {VLA-RL}: Towards masterful and general robotic manipulation with
  scalable reinforcement learning.
\newblock \emph{arXiv preprint arXiv:2505.18719}, 2025.

\bibitem[Li et~al.(2026)Li, Zuo, Yu, Zhang, Yang, Zhang, Zhu, Zhang, Chen, Cui,
  Wang, Luo, Fan, Sun, Zeng, Pang, Zhang, Wang, Mu, Zhou, and
  Ding]{li2026simplevlarl}
Haozhan Li, Yuxin Zuo, Jiale Yu, Yuhao Zhang, Zhaohui Yang, Kaiyan Zhang,
  Xuekai Zhu, Yuchen Zhang, Tianxing Chen, Ganqu Cui, Dehui Wang, Dingxiang
  Luo, Yuchen Fan, Youbang Sun, Jia Zeng, Jiangmiao Pang, Shanghang Zhang,
  Yu~Wang, Yao Mu, Bowen Zhou, and Ning Ding.
\newblock {SimpleVLA-RL}: Scaling {VLA} training via reinforcement learning.
\newblock In \emph{International Conference on Learning Representations
  (ICLR)}, 2026.

\bibitem[Liu et~al.(2026{\natexlab{a}})Liu, Liu, Wang, Zhuang, Liang, Yang, Xu,
  Wang, Liu, and Han]{liu2026ttvla}
Changyu Liu, Yiyang Liu, Taowen Wang, Qiao Zhuang, James~Chenhao Liang, Wenhao
  Yang, Renjing Xu, Qifan Wang, Dongfang Liu, and Cheng Han.
\newblock On-the-fly {VLA} adaptation via test-time reinforcement learning.
\newblock \emph{arXiv preprint arXiv:2601.06748}, 2026{\natexlab{a}}.

\bibitem[Liu et~al.(2023)Liu, Zhu, Gao, Feng, Liu, Zhu, and
  Stone]{liu2023libero}
Bo~Liu, Yifeng Zhu, Chongkai Gao, Yihao Feng, Qiang Liu, Yuke Zhu, and Peter
  Stone.
\newblock {LIBERO}: Benchmarking knowledge transfer for lifelong robot
  learning.
\newblock In \emph{Advances in Neural Information Processing Systems (NeurIPS)
  Datasets and Benchmarks Track}, 2023.

\bibitem[Wan et~al.(2024)Wan, Zhu, Shah, and Zhu]{wan2024lotus}
Weikang Wan, Yifeng Zhu, Rutav Shah, and Yuke Zhu.
\newblock {LOTUS}: Continual imitation learning for robot manipulation through
  unsupervised skill discovery.
\newblock In \emph{IEEE International Conference on Robotics and Automation
  (ICRA)}, 2024.

\bibitem[Roy et~al.(2025)Roy, Dissanayake, Tidd, and
  Moghadam]{roy2025m2distill}
Kaushik Roy, Akila Dissanayake, Brendan Tidd, and Peyman Moghadam.
\newblock {M2Distill}: Multi-modal distillation for lifelong imitation
  learning.
\newblock In \emph{IEEE International Conference on Robotics and Automation
  (ICRA)}, 2025.

\bibitem[Liu et~al.(2026{\natexlab{b}})Liu, Kim, Liu, Liu, and
  Zhu]{liu2026forgetmenot}
Huihan Liu, Changyeon Kim, Bo~Liu, Minghuan Liu, and Yuke Zhu.
\newblock Pretrained vision-language-action models are surprisingly resistant
  to forgetting in continual learning.
\newblock \emph{arXiv preprint arXiv:2603.03818}, 2026{\natexlab{b}}.

\bibitem[Zhu et~al.(2026)Zhu, Hong, Sun, Xu, He, Chen, Wang, Yuan, Zeng, and
  Chen]{zhu2026realcl}
Jiarun Zhu, Yijun Hong, Xiaoquan Sun, Zetian Xu, Qijun He, Haijier Chen,
  Zhiyong Wang, Mingqi Yuan, Wenjun Zeng, and Jiayu Chen.
\newblock Can vision-language-action models learn from real-world data
  continually without forgetting?
\newblock \emph{arXiv preprint arXiv:2605.26820}, 2026.

\bibitem[Kirkpatrick et~al.(2017)Kirkpatrick, Pascanu, Rabinowitz, Veness,
  Desjardins, Rusu, Milan, Quan, Ramalho, Grabska-Barwi{\'n}ska, Hassabis,
  Clopath, Kumaran, and Hadsell]{kirkpatrick2017overcoming}
James Kirkpatrick, Razvan Pascanu, Neil Rabinowitz, Joel Veness, Guillaume
  Desjardins, Andrei~A. Rusu, Kieran Milan, John Quan, Tiago Ramalho, Agnieszka
  Grabska-Barwi{\'n}ska, Demis Hassabis, Claudia Clopath, Dharshan Kumaran, and
  Raia Hadsell.
\newblock Overcoming catastrophic forgetting in neural networks.
\newblock \emph{Proceedings of the National Academy of Sciences}, 114\penalty0
  (13):\penalty0 3521--3526, 2017.

\bibitem[Rolnick et~al.(2019)Rolnick, Ahuja, Schwarz, Lillicrap, and
  Wayne]{rolnick2019experience}
David Rolnick, Arun Ahuja, Jonathan Schwarz, Timothy~P. Lillicrap, and Greg
  Wayne.
\newblock Experience replay for continual learning.
\newblock In \emph{Advances in Neural Information Processing Systems
  (NeurIPS)}, 2019.

\bibitem[Chaudhry et~al.(2019{\natexlab{a}})Chaudhry, Rohrbach, Elhoseiny,
  Ajanthan, Dokania, Torr, and Ranzato]{chaudhry2019tiny}
Arslan Chaudhry, Marcus Rohrbach, Mohamed Elhoseiny, Thalaiyasingam Ajanthan,
  Puneet~K. Dokania, Philip H.~S. Torr, and Marc'Aurelio Ranzato.
\newblock On tiny episodic memories in continual learning.
\newblock \emph{arXiv preprint arXiv:1902.10486}, 2019{\natexlab{a}}.

\bibitem[Lopez-Paz and Ranzato(2017)]{lopezpaz2017gradient}
David Lopez-Paz and Marc'Aurelio Ranzato.
\newblock Gradient episodic memory for continual learning.
\newblock In \emph{Advances in Neural Information Processing Systems
  (NeurIPS)}, 2017.

\bibitem[Chaudhry et~al.(2019{\natexlab{b}})Chaudhry, Ranzato, Rohrbach, and
  Elhoseiny]{chaudhry2019efficient}
Arslan Chaudhry, Marc'Aurelio Ranzato, Marcus Rohrbach, and Mohamed Elhoseiny.
\newblock Efficient lifelong learning with {A-GEM}.
\newblock In \emph{International Conference on Learning Representations
  (ICLR)}, 2019{\natexlab{b}}.

\bibitem[Saha et~al.(2021)Saha, Garg, and Roy]{saha2021gradient}
Gobinda Saha, Isha Garg, and Kaushik Roy.
\newblock Gradient projection memory for continual learning.
\newblock In \emph{International Conference on Learning Representations
  (ICLR)}, 2021.

\bibitem[Buzzega et~al.(2020)Buzzega, Boschini, Porrello, Abati, and
  Calderara]{buzzega2020dark}
Pietro Buzzega, Matteo Boschini, Angelo Porrello, Davide Abati, and Simone
  Calderara.
\newblock Dark experience for general continual learning: A strong, simple
  baseline.
\newblock In \emph{Advances in Neural Information Processing Systems
  (NeurIPS)}, 2020.

\bibitem[Riemer et~al.(2019)Riemer, Cases, Ajemian, Liu, Rish, Tu, and
  Tesauro]{riemer2019learning}
Matthew Riemer, Ignacio Cases, Robert Ajemian, Miao Liu, Irina Rish, Yuhai Tu,
  and Gerald Tesauro.
\newblock Learning to learn without forgetting by maximizing transfer and
  minimizing interference.
\newblock In \emph{International Conference on Learning Representations
  (ICLR)}, 2019.

\bibitem[Aljundi et~al.(2019{\natexlab{a}})Aljundi, Caccia, Belilovsky, Caccia,
  Lin, Charlin, and Tuytelaars]{aljundi2019online}
Rahaf Aljundi, Lucas Caccia, Eugene Belilovsky, Massimo Caccia, Min Lin,
  Laurent Charlin, and Tinne Tuytelaars.
\newblock Online continual learning with maximally interfered retrieval.
\newblock In \emph{Advances in Neural Information Processing Systems
  (NeurIPS)}, 2019{\natexlab{a}}.

\bibitem[Aljundi et~al.(2019{\natexlab{b}})Aljundi, Lin, Goujaud, and
  Bengio]{aljundi2019gradient}
Rahaf Aljundi, Min Lin, Baptiste Goujaud, and Yoshua Bengio.
\newblock Gradient based sample selection for online continual learning.
\newblock In \emph{Advances in Neural Information Processing Systems
  (NeurIPS)}, 2019{\natexlab{b}}.

\bibitem[Yoon et~al.(2022)Yoon, Madaan, Yang, and Hwang]{yoon2022online}
Jaehong Yoon, Divyam Madaan, Eunho Yang, and Sung~Ju Hwang.
\newblock Online coreset selection for rehearsal-based continual learning.
\newblock In \emph{International Conference on Learning Representations
  (ICLR)}, 2022.

\bibitem[Tiwari et~al.(2022)Tiwari, Killamsetty, Iyer, and
  Shenoy]{tiwari2022gcr}
Rishabh Tiwari, Krishnateja Killamsetty, Rishabh Iyer, and Pradeep Shenoy.
\newblock {GCR}: Gradient coreset based replay buffer selection for continual
  learning.
\newblock In \emph{IEEE/CVF Conference on Computer Vision and Pattern
  Recognition (CVPR)}, 2022.

\bibitem[Shim et~al.(2021)Shim, Mai, Jeong, Sanner, Kim, and
  Jang]{shim2021online}
Dongsub Shim, Zheda Mai, Jihwan Jeong, Scott Sanner, Hyunwoo Kim, and Jongseong
  Jang.
\newblock Online class-incremental continual learning with adversarial shapley
  value.
\newblock In \emph{AAAI Conference on Artificial Intelligence}, 2021.

\bibitem[Isele and Cosgun(2018)]{isele2018selective}
David Isele and Akansel Cosgun.
\newblock Selective experience replay for lifelong learning.
\newblock In \emph{AAAI Conference on Artificial Intelligence}, 2018.

\bibitem[Schaul et~al.(2016)Schaul, Quan, Antonoglou, and
  Silver]{schaul2016prioritized}
Tom Schaul, John Quan, Ioannis Antonoglou, and David Silver.
\newblock Prioritized experience replay.
\newblock In \emph{International Conference on Learning Representations
  (ICLR)}, 2016.

\bibitem[Yu et~al.(2020)Yu, Kumar, Gupta, Levine, Hausman, and
  Finn]{yu2020gradient}
Tianhe Yu, Saurabh Kumar, Abhishek Gupta, Sergey Levine, Karol Hausman, and
  Chelsea Finn.
\newblock Gradient surgery for multi-task learning.
\newblock In \emph{Advances in Neural Information Processing Systems
  (NeurIPS)}, 2020.

\bibitem[Scialom et~al.(2022)Scialom, Chakrabarty, and
  Muresan]{scialom2022fine}
Thomas Scialom, Tuhin Chakrabarty, and Smaranda Muresan.
\newblock Fine-tuned language models are continual learners.
\newblock In \emph{Conference on Empirical Methods in Natural Language
  Processing (EMNLP)}, 2022.

\bibitem[Luo et~al.(2023)Luo, Yang, Meng, Li, Zhou, and
  Zhang]{luo2023empirical}
Yun Luo, Zhen Yang, Fandong Meng, Yafu Li, Jie Zhou, and Yue Zhang.
\newblock An empirical study of catastrophic forgetting in large language
  models during continual fine-tuning.
\newblock \emph{arXiv preprint arXiv:2308.08747}, 2023.

\bibitem[Ibrahim et~al.(2024)Ibrahim, Th{\'e}rien, Gupta, Richter, Anthony,
  Lesort, Belilovsky, and Rish]{ibrahim2024simple}
Adam Ibrahim, Benjamin Th{\'e}rien, Kshitij Gupta, Mats~L. Richter, Quentin
  Anthony, Timoth{\'e}e Lesort, Eugene Belilovsky, and Irina Rish.
\newblock Simple and scalable strategies to continually pre-train large
  language models.
\newblock \emph{arXiv preprint arXiv:2403.08763}, 2024.

\bibitem[Blundell et~al.(2016)Blundell, Uria, Pritzel, Li, Ruderman, Leibo,
  Rae, Wierstra, and Hassabis]{blundell2016model}
Charles Blundell, Benigno Uria, Alexander Pritzel, Yazhe Li, Avraham Ruderman,
  Joel~Z. Leibo, Jack Rae, Daan Wierstra, and Demis Hassabis.
\newblock Model-free episodic control.
\newblock \emph{arXiv preprint arXiv:1606.04460}, 2016.

\bibitem[Syed et~al.(2026{\natexlab{c}})Syed, Jakobsson, Sachdev, and
  Ichnowski]{syed2026notalllayers}
Shahram~Najam Syed, Arthur Jakobsson, Prayuj Sachdev, and Jeffrey Ichnowski.
\newblock Not all layers need tuning: Diagnosing and directing adaptation in
  vision-language-action models.
\newblock \emph{arXiv preprint arXiv:2609.18084}, 2026{\natexlab{c}}.

\bibitem[Pritzel et~al.(2017)Pritzel, Uria, Srinivasan, Puigdom{\`e}nech,
  Vinyals, Hassabis, Wierstra, and Blundell]{pritzel2017neural}
Alexander Pritzel, Benigno Uria, Sriram Srinivasan, Adri{\`a} Puigdom{\`e}nech,
  Oriol Vinyals, Demis Hassabis, Daan Wierstra, and Charles Blundell.
\newblock Neural episodic control.
\newblock In \emph{International Conference on Machine Learning (ICML)}, 2017.

\bibitem[Chen et~al.(2026)Chen, Wang, Guo, Cai, Zhang, Li, Zhao, and
  Guo]{chen2026phaser}
Ziyang Chen, Shaoguang Wang, Weiyu Guo, Qianyi Cai, He~Zhang, Pengteng Li,
  Yiren Zhao, and Yandong Guo.
\newblock {PHASER}: Phase-aware and semantic experience replay for
  vision-language-action models.
\newblock \emph{arXiv preprint arXiv:2606.03598}, 2026.

\bibitem[Yu et~al.(2026)Yu, Yu, Lin, Zang, Yan, Jiang, Guo, Li, Chen, Xu, Fu,
  Zhou, Shi, Ren, Liu, Wu, Wang, Wu, Dai, Yang, Huang, Yue, Yin, Chen, Chen,
  Zhu, Xiao, Li, Wu, Cai, Chen, Tan, Liu, Yan, Zhang, Zeng, Zhou, Huang, Chen,
  Ren, Zhang, Li, Yao, and Wang]{yu2026fleet}
Chao Yu, Shu'ang Yu, Hao Lin, Hongzhi Zang, Yuxiang Yan, Chenxi Jiang, Zhen
  Guo, Chuankang Li, Yihao Chen, Xin Xu, Xu~Fu, Jiakai Zhou, Liangzhi Shi,
  Hongyi Ren, Yiwei Liu, Jing Wu, Yuanqing Wang, Chen Wu, Bo~Dai, Chunyu Yang,
  Hongliang Huang, Shuoyu Yue, Weiqi Yin, Yinuo Chen, Ruihua Chen, Chunyang
  Zhu, Han Xiao, Yanghao Li, Ruipu Wu, Zhikai Cai, Xiu Chen, Xu~Tan, Si~Liu,
  Yuchen Yan, Jialin Zhang, Wen Zeng, Yiming Zhou, Zixiao Huang, Xinlei Chen,
  Guanghui Ren, Quanlu Zhang, Boxun Li, Maoqing Yao, and Yu~Wang.
\newblock Learning from fleet experience: Collective experience learning across
  96 robots.
\newblock \emph{arXiv preprint arXiv:2610.25736}, 2026.

\bibitem[Yang et~al.(2026)Yang, Liu, Li, Xiao, Zhu, and Li]{yang2026icivla}
Songhua Yang, Ziyu Liu, Xuetao Li, Ruqi Xiao, Kangxin Zhu, and Miao Li.
\newblock {ICI-VLA}: In-context imitation with spatiotemporally aligned
  demonstrations for vision-language-action models.
\newblock \emph{arXiv preprint arXiv:2609.07581}, 2026.

\bibitem[Li et~al.(2025)Li, Guo, Wu, Wang, Deng, Weng, Tan, and
  Wang]{li2025mapvla}
Runhao Li, Wenkai Guo, Zhenyu Wu, Changyuan Wang, Haoyuan Deng, Zhenyu Weng,
  Yap-Peng Tan, and Ziwei Wang.
\newblock {MAP-VLA}: Memory-augmented prompting for vision-language-action
  model in robotic manipulation.
\newblock \emph{arXiv preprint arXiv:2511.09516}, 2025.

\bibitem[Liu et~al.(2026{\natexlab{c}})Liu, Wang, Wu, He, Zhan, Ma, Chen, Ge,
  Tang, Gu, Zhang, Wang, Niu, Dong, Zhu, Darrell, Fan, Han, and
  Cai]{liu2026robotaembed}
Yunze Liu, Jing Wang, Shenrui Wu, Wenkun He, Guanqi Zhan, Xianzheng Ma, Junyu
  Chen, Wenhang Ge, Haozhan Tang, Yuchao Gu, Zhuoyang Zhang, Zekai Wang,
  Dantong Niu, Zhen Dong, Yuke Zhu, Trevor Darrell, Linxi Fan, Song Han, and
  Han Cai.
\newblock {Robota-Embed}: Unified {VLA} embeddings for robot in-context
  learning and evolution.
\newblock \emph{arXiv preprint arXiv:2610.19495}, 2026{\natexlab{c}}.

\bibitem[Wu et~al.(2025)Wu, Ji, Li, Zhang, He, Xie, Zhang, Bayramli, Ding, and
  Lu]{wu2025dejavu}
Shaokai Wu, Yanbiao Ji, Qiuchang Li, Zhiyi Zhang, Qichen He, Wenyuan Xie,
  Guodong Zhang, Bayram Bayramli, Yue Ding, and Hongtao Lu.
\newblock Dejavu: Towards experience feedback learning for embodied
  intelligence.
\newblock \emph{arXiv preprint arXiv:2510.10181}, 2025.

\bibitem[Syed et~al.(2026{\natexlab{d}})Syed, Jakobsson, Lin, Sachdev, and
  Ichnowski]{syed2026thing}
Shahram~Najam Syed, Arthur Jakobsson, Chien~Erh Lin, Prayuj Sachdev, and
  Jeffrey Ichnowski.
\newblock {THING}: Driving frozen vision-based robot policies by active touch.
\newblock \emph{arXiv preprint arXiv:2612.09138}, 2026{\natexlab{d}}.

\bibitem[Sridhar et~al.(2025{\natexlab{a}})Sridhar, Dutta, Jayaraman, and
  Lee]{sridhar2025ricl}
Kaustubh Sridhar, Souradeep Dutta, Dinesh Jayaraman, and Insup Lee.
\newblock {RICL}: Adding in-context adaptability to pre-trained
  vision-language-action models.
\newblock In \emph{Conference on Robot Learning (CoRL)}, 2025{\natexlab{a}}.

\bibitem[Sridhar et~al.(2025{\natexlab{b}})Sridhar, Dutta, Jayaraman, and
  Lee]{sridhar2025regent}
Kaustubh Sridhar, Souradeep Dutta, Dinesh Jayaraman, and Insup Lee.
\newblock {REGENT}: A retrieval-augmented generalist agent that can act
  in-context in new environments.
\newblock In \emph{International Conference on Learning Representations
  (ICLR)}, 2025{\natexlab{b}}.

\bibitem[Liu et~al.(2026{\natexlab{d}})Liu, K{\"o}ster, Zheng, and
  Khajavi]{liu2026whenretrieval}
Zixuan Liu, Joris K{\"o}ster, Zizhan Zheng, and Siavash Khajavi.
\newblock When does retrieval help? a study of in-context adaptation in
  vision-language-action models.
\newblock In \emph{NeurIPS Workshop}, 2026{\natexlab{d}}.
\newblock arXiv:2610.05492.

\bibitem[Zhu et~al.(2024)Zhu, Ou, Mou, and Tang]{zhu2024raea}
Yichen Zhu, Zhicai Ou, Xiaofeng Mou, and Jian Tang.
\newblock Retrieval-augmented embodied agents.
\newblock In \emph{IEEE/CVF Conference on Computer Vision and Pattern
  Recognition (CVPR)}, 2024.

\bibitem[Sridhar et~al.(2026)Sridhar, Pan, Sharma, and Finn]{sridhar2026memer}
Ajay Sridhar, Jennifer Pan, Satvik Sharma, and Chelsea Finn.
\newblock {MemER}: Scaling up memory for robot control via experience
  retrieval.
\newblock In \emph{International Conference on Learning Representations
  (ICLR)}, 2026.

\bibitem[Shah et~al.(2026)Shah, Li, Bello, Zhu, and
  Mart{\'i}n-Mart{\'i}n]{shah2026halo}
Rutav Shah, Yisu Li, Femi Bello, Yuke Zhu, and Roberto Mart{\'i}n-Mart{\'i}n.
\newblock Memory retrieval in visuomotor policies for long-horizon robot
  control.
\newblock In \emph{Robotics: Science and Systems (RSS)}, 2026.

\bibitem[Pari et~al.(2022)Pari, Shafiullah, Arunachalam, and
  Pinto]{pari2022vinn}
Jyothish Pari, Nur Muhammad~Mahi Shafiullah, Sridhar~Pandian Arunachalam, and
  Lerrel Pinto.
\newblock The surprising effectiveness of representation learning for visual
  imitation.
\newblock In \emph{Robotics: Science and Systems (RSS)}, 2022.

\bibitem[Du et~al.(2023)Du, Nair, Sadigh, and Finn]{du2023behavior}
Maximilian Du, Suraj Nair, Dorsa Sadigh, and Chelsea Finn.
\newblock Behavior retrieval: Few-shot imitation learning by querying unlabeled
  datasets.
\newblock In \emph{Robotics: Science and Systems (RSS)}, 2023.

\bibitem[Nasiriany et~al.(2022)Nasiriany, Gao, Mandlekar, and
  Zhu]{nasiriany2022sailor}
Soroush Nasiriany, Tian Gao, Ajay Mandlekar, and Yuke Zhu.
\newblock Learning and retrieval from prior data for skill-based imitation
  learning.
\newblock In \emph{Conference on Robot Learning (CoRL)}, 2022.

\bibitem[Lin et~al.(2024)Lin, Cui, Xie, Hua, and Sadigh]{lin2024flowretrieval}
Li-Heng Lin, Yuchen Cui, Amber Xie, Tianyu Hua, and Dorsa Sadigh.
\newblock {FlowRetrieval}: Flow-guided data retrieval for few-shot imitation
  learning.
\newblock In \emph{Conference on Robot Learning (CoRL)}, 2024.

\bibitem[Memmel et~al.(2025)Memmel, Berg, Chen, Gupta, and
  Francis]{memmel2025strap}
Marius Memmel, Jacob Berg, Bingqing Chen, Abhishek Gupta, and Jonathan Francis.
\newblock {STRAP}: Robot sub-trajectory retrieval for augmented policy
  learning.
\newblock In \emph{International Conference on Learning Representations
  (ICLR)}, 2025.

\bibitem[Kumar et~al.(2025)Kumar, Dass, Pavlakos, and
  Mart{\'i}n-Mart{\'i}n]{kumar2025collage}
Sateesh Kumar, Shivin Dass, Georgios Pavlakos, and Roberto
  Mart{\'i}n-Mart{\'i}n.
\newblock {COLLAGE}: Adaptive fusion-based retrieval for augmented policy
  learning.
\newblock In \emph{Conference on Robot Learning (CoRL)}, 2025.

\bibitem[Xie et~al.(2025)Xie, Chand, Sadigh, and Hejna]{xie2025iwr}
Amber Xie, Rahul Chand, Dorsa Sadigh, and Joey Hejna.
\newblock Data retrieval with importance weights for few-shot imitation
  learning.
\newblock In \emph{Conference on Robot Learning (CoRL)}, 2025.

\bibitem[Siburian et~al.(2026)Siburian, Beltran-Hernandez, Matsushima, Iwasawa,
  Hamaya, and Nishimura]{siburian2026phase}
Jeremy Siburian, Cristian~C. Beltran-Hernandez, Tatsuya Matsushima, Yusuke
  Iwasawa, Masashi Hamaya, and Mai Nishimura.
\newblock {PHASE}: Compliance-enabled tactile phase retrieval for few-shot
  insertion learning.
\newblock \emph{arXiv preprint arXiv:2609.30889}, 2026.

\bibitem[Kang et~al.(2026)Kang, Lee, Zhuang, Zhong, and Kuo]{kang2026rara}
Xuhui Kang, Sung-Wook Lee, Yan Zhuang, Tianle Zhong, and Yen-Ling Kuo.
\newblock {RARA}: Robust policy fine-tuning through retrieval-anchored
  representation alignment for robotic manipulation.
\newblock \emph{arXiv preprint arXiv:2610.13578}, 2026.

\bibitem[Hejna et~al.(2024)Hejna, Bhateja, Jiang, Pertsch, and
  Sadigh]{hejna2024remix}
Joey Hejna, Chethan Bhateja, Yichen Jiang, Karl Pertsch, and Dorsa Sadigh.
\newblock Re-mix: Optimizing data mixtures for large scale imitation learning.
\newblock In \emph{Conference on Robot Learning (CoRL)}, 2024.

\bibitem[Dass et~al.(2026)Dass, Khaddaj, Engstrom, M{\k{a}}dry, Ilyas, and
  Mart{\'i}n-Mart{\'i}n]{dass2026datamil}
Shivin Dass, Alaa Khaddaj, Logan Engstrom, Aleksander M{\k{a}}dry, Andrew
  Ilyas, and Roberto Mart{\'i}n-Mart{\'i}n.
\newblock {DataMIL}: Selecting data for robot imitation learning with
  datamodels.
\newblock In \emph{International Conference on Learning Representations
  (ICLR)}, 2026.

\bibitem[Agia et~al.(2025)Agia, Sinha, Yang, Antonova, Pavone, Nishimura,
  Itkina, and Bohg]{agia2025cupid}
Christopher Agia, Rohan Sinha, Jingyun Yang, Rika Antonova, Marco Pavone,
  Haruki Nishimura, Masha Itkina, and Jeannette Bohg.
\newblock {CUPID}: Curating data your robot loves with influence functions.
\newblock In \emph{Conference on Robot Learning (CoRL)}, 2025.

\bibitem[Sermanet et~al.(2018)Sermanet, Lynch, Chebotar, Hsu, Jang, Schaal, and
  Levine]{sermanet2018tcn}
Pierre Sermanet, Corey Lynch, Yevgen Chebotar, Jasmine Hsu, Eric Jang, Stefan
  Schaal, and Sergey Levine.
\newblock Time-contrastive networks: Self-supervised learning from video.
\newblock In \emph{IEEE International Conference on Robotics and Automation
  (ICRA)}, 2018.

\bibitem[Dwibedi et~al.(2019)Dwibedi, Aytar, Tompson, Sermanet, and
  Zisserman]{dwibedi2019tcc}
Debidatta Dwibedi, Yusuf Aytar, Jonathan Tompson, Pierre Sermanet, and Andrew
  Zisserman.
\newblock Temporal cycle-consistency learning.
\newblock In \emph{IEEE/CVF Conference on Computer Vision and Pattern
  Recognition (CVPR)}, 2019.

\bibitem[Chang et~al.(2019)Chang, Huang, Sui, Fei-Fei, and
  Niebles]{chang2019d3tw}
Chien-Yi Chang, De-An Huang, Yanan Sui, Li~Fei-Fei, and Juan~Carlos Niebles.
\newblock {D3TW}: Discriminative differentiable dynamic time warping for weakly
  supervised action alignment and segmentation.
\newblock In \emph{IEEE/CVF Conference on Computer Vision and Pattern
  Recognition (CVPR)}, 2019.

\bibitem[Hadji et~al.(2021)Hadji, Derpanis, and
  Jepson]{hadji2021representation}
Isma Hadji, Konstantinos~G. Derpanis, and Allan~D. Jepson.
\newblock Representation learning via global temporal alignment and
  cycle-consistency.
\newblock In \emph{IEEE/CVF Conference on Computer Vision and Pattern
  Recognition (CVPR)}, 2021.

\bibitem[Liu et~al.(2022)Liu, Tekin, Coskun, Vineet, Fua, and
  Pollefeys]{liu2022learning}
Weizhe Liu, Bugra Tekin, Huseyin Coskun, Vibhav Vineet, Pascal Fua, and Marc
  Pollefeys.
\newblock Learning to align sequential actions in the wild.
\newblock In \emph{IEEE/CVF Conference on Computer Vision and Pattern
  Recognition (CVPR)}, 2022.

\bibitem[Chen et~al.(2022)Chen, Wei, Li, and Cai]{chen2022frame}
Minghao Chen, Fangyun Wei, Chong Li, and Deng Cai.
\newblock Frame-wise action representations for long videos via sequence
  contrastive learning.
\newblock In \emph{IEEE/CVF Conference on Computer Vision and Pattern
  Recognition (CVPR)}, 2022.

\bibitem[Zakka et~al.(2021)Zakka, Zeng, Florence, Tompson, Bohg, and
  Dwibedi]{zakka2021xirl}
Kevin Zakka, Andy Zeng, Pete Florence, Jonathan Tompson, Jeannette Bohg, and
  Debidatta Dwibedi.
\newblock {XIRL}: Cross-embodiment inverse reinforcement learning.
\newblock In \emph{Conference on Robot Learning (CoRL)}, 2021.

\bibitem[Ma et~al.(2023{\natexlab{a}})Ma, Sodhani, Jayaraman, Bastani, Kumar,
  and Zhang]{ma2023vip}
Yecheng~Jason Ma, Shagun Sodhani, Dinesh Jayaraman, Osbert Bastani, Vikash
  Kumar, and Amy Zhang.
\newblock {VIP}: Towards universal visual reward and representation via
  value-implicit pre-training.
\newblock In \emph{International Conference on Learning Representations
  (ICLR)}, 2023{\natexlab{a}}.

\bibitem[Ma et~al.(2023{\natexlab{b}})Ma, Liang, Som, Kumar, Zhang, Bastani,
  and Jayaraman]{ma2023liv}
Yecheng~Jason Ma, William Liang, Vaidehi Som, Vikash Kumar, Amy Zhang, Osbert
  Bastani, and Dinesh Jayaraman.
\newblock {LIV}: Language-image representations and rewards for robotic
  control.
\newblock In \emph{International Conference on Machine Learning (ICML)},
  2023{\natexlab{b}}.

\bibitem[Nair et~al.(2022)Nair, Rajeswaran, Kumar, Finn, and
  Gupta]{nair2022r3m}
Suraj Nair, Aravind Rajeswaran, Vikash Kumar, Chelsea Finn, and Abhinav Gupta.
\newblock {R3M}: A universal visual representation for robot manipulation.
\newblock In \emph{Conference on Robot Learning (CoRL)}, 2022.

\bibitem[Ma et~al.(2025)Ma, Hejna, Wahid, Fu, Shah, Liang, Xu, Kirmani, Xu,
  Driess, Xiao, Tompson, Bastani, Jayaraman, Yu, Zhang, Sadigh, and
  Xia]{ma2025vision}
Yecheng~Jason Ma, Joey Hejna, Ayzaan Wahid, Chuyuan Fu, Dhruv Shah, Jacky
  Liang, Zhuo Xu, Sean Kirmani, Peng Xu, Danny Driess, Ted Xiao, Jonathan
  Tompson, Osbert Bastani, Dinesh Jayaraman, Wenhao Yu, Tingnan Zhang, Dorsa
  Sadigh, and Fei Xia.
\newblock Vision language models are in-context value learners.
\newblock In \emph{International Conference on Learning Representations
  (ICLR)}, 2025.

\bibitem[Paraschos et~al.(2013)Paraschos, Daniel, Peters, and
  Neumann]{paraschos2013probabilistic}
Alexandros Paraschos, Christian Daniel, Jan Peters, and Gerhard Neumann.
\newblock Probabilistic movement primitives.
\newblock In \emph{Advances in Neural Information Processing Systems
  (NeurIPS)}, 2013.

\bibitem[Ijspeert et~al.(2013)Ijspeert, Nakanishi, Hoffmann, Pastor, and
  Schaal]{ijspeert2013dynamical}
Auke~Jan Ijspeert, Jun Nakanishi, Heiko Hoffmann, Peter Pastor, and Stefan
  Schaal.
\newblock Dynamical movement primitives: Learning attractor models for motor
  behaviors.
\newblock \emph{Neural Computation}, 25\penalty0 (2):\penalty0 328--373, 2013.

\bibitem[Kipf et~al.(2019)Kipf, Li, Dai, Zambaldi, Sanchez-Gonzalez,
  Grefenstette, Kohli, and Battaglia]{kipf2019compile}
Thomas Kipf, Yujia Li, Hanjun Dai, Vinicius Zambaldi, Alvaro Sanchez-Gonzalez,
  Edward Grefenstette, Pushmeet Kohli, and Peter Battaglia.
\newblock {CompILE}: Compositional imitation learning and execution.
\newblock In \emph{International Conference on Machine Learning (ICML)}, 2019.

\bibitem[Wen et~al.(2021)Wen, Lin, Qian, Gao, and Jayaraman]{wen2021keyframe}
Chuan Wen, Jierui Lin, Jianing Qian, Yang Gao, and Dinesh Jayaraman.
\newblock Keyframe-focused visual imitation learning.
\newblock In \emph{International Conference on Machine Learning (ICML)}, 2021.

\bibitem[Wen et~al.(2020)Wen, Lin, Darrell, Jayaraman, and
  Gao]{wen2020fighting}
Chuan Wen, Jierui Lin, Trevor Darrell, Dinesh Jayaraman, and Yang Gao.
\newblock Fighting copycat agents in behavioral cloning from observation
  histories.
\newblock In \emph{Advances in Neural Information Processing Systems
  (NeurIPS)}, 2020.

\bibitem[de~Haan et~al.(2019)de~Haan, Jayaraman, and Levine]{dehaan2019causal}
Pim de~Haan, Dinesh Jayaraman, and Sergey Levine.
\newblock Causal confusion in imitation learning.
\newblock In \emph{Advances in Neural Information Processing Systems
  (NeurIPS)}, 2019.

\bibitem[Whitehead and Ballard(1991)]{whitehead1991learning}
Steven~D. Whitehead and Dana~H. Ballard.
\newblock Learning to perceive and act by trial and error.
\newblock \emph{Machine Learning}, 7:\penalty0 45--83, 1991.

\bibitem[Lian et~al.(2026)Lian, Yu, Lin, Shen, Yang, Jin, Liu, Wu, Yuan, Huang,
  and Chen]{lian2026intentvla}
Shijie Lian, Bin Yu, Xiaopeng Lin, Zhaolong Shen, Laurence~Tianruo Yang, Yurun
  Jin, Haishan Liu, Changti Wu, Hang Yuan, Cong Huang, and Kai Chen.
\newblock {IntentVLA}: Short-horizon intent modeling for aliased robot
  manipulation.
\newblock In \emph{Conference on Empirical Methods in Natural Language
  Processing (EMNLP)}, 2026.
\newblock arXiv:2605.14712.

\end{thebibliography}
